\documentclass[sigconf,nonacm]{acmart}

\usepackage{xspace}
\usepackage{graphicx} % Required for inserting images
\usepackage{subcaption}
\usepackage{todonotes}
\usepackage{listings}
\usepackage{nicefrac}
\usepackage{tikz}
\usetikzlibrary{arrows.meta, positioning,calc, fit, backgrounds}

\AtBeginDocument{%
  }

\lstdefinelanguage{MDSL}{
    keywords={scenario, do, import, with, until},
    keywords=[2]{
        serial, parallel, hold, navigate_to, land, maintain,
        follow_path, sinusoidal_arch, line, position,
        minimum_duration, speed, ground_altitude,
        maximum_horizontal_speed, maximum_vertical_speed,
        maximum_acceleration_per_axis, maximum_jerk_per_axis,
        parked, driving, hovering, landed,
        posr, ahead, behind, left, right, above, below,
        cling, aligned, near, impacts, separation,
        hold_ratio, tracking_error
    },
    basicstyle=\footnotesize\ttfamily,
    keywordstyle=\color{blue}\bfseries,
    keywordstyle=[2]\color{red!50!blue},
    commentstyle=\color{black!40}\itshape,
    sensitive=false,
    morecomment=[l]{\#},
    showstringspaces=false,
    breaklines=true,
    columns=fullflexible,
    keepspaces=true
}

\title[Multi-Domain Scenario Specification and Simulation]{Multi-Domain Scenario Specification and Simulation}
\author{Mihaela-Larisa Clement}
\affiliation{%
  \institution{TU Wien}
  \city{Vienna}
  \country{Austria}}
\affiliation{%
  \institution{AIT Austrian Institute of Technology}
  \city{Vienna}
  \country{Austria}}
\author{Ezio Bartocci}
\affiliation{%
  \institution{TU Wien}
  \city{Vienna}
  \country{Austria}}
\author{Michele Chiari}
\affiliation{%
  \institution{AIT Austrian Institute of Technology}
  \city{Vienna}
  \country{Austria}}
\author{Alessio Gambi}
\affiliation{%
  \institution{AIT Austrian Institute of Technology}
  \city{Vienna}
  \country{Austria}}
\author{Cristinel Mateis}
\affiliation{%
  \institution{AIT Austrian Institute of Technology}
  \city{Vienna}
  \country{Austria}}
\author{Dejan Nickovic}
\affiliation{%
  \institution{AIT Austrian Institute of Technology}
  \city{Vienna}
  \country{Austria}}
\author{Benjamin Rainer}
\affiliation{%
  \institution{AIT Austrian Institute of Technology}
  \city{Vienna}
  \country{Austria}}
\renewcommand{\shortauthors}{Clement et al.}

\newcommand{\vvector}[1]{\textbf{#1}}
\renewcommand{\position}{\textsf{pos}}

\newcommand{\R}{\mathbb{R}}

\newcommand{\dur}{\textsf{dur}}
\newcommand*{\orientation}{\mathsf{orientation}}

\newcommand*{\relpos}{\operatorname{pos}_\mathrm{r}}
\newcommand*{\intv}[1]{\overline{#1}}
\newcommand*{\contact}{\operatorname{contact}}

\newcommand{\approach}{\textsc{Command}\xspace}
\newcommand{\dsl}{\textsc{CommanDSL}\xspace}

\begin{document}

\begin{abstract}
Multi-domain autonomous systems, in which heterogeneous agents, such as unmanned aerial vehicles, ground vehicles, and ships operate together, are becoming central in many critical domains, including disaster response, environmental monitoring, and logistics.
%in three-dimensional environments
Scenario-based testing in simulation environments provides a safe and efficient means of validating these systems across diverse operational situations. However, existing scenario-based testing frameworks predominantly target individual domains and lack support for specifying and executing multi-domain scenarios involving heterogeneous autonomous systems.
%Safely and efficiently validating these systems requires testing them in many simulated scenarios, but existing scenario description languages and testing pipelines do not effectively handle the complexity of operating and cooperating in heterogeneous environments. 

We bridge this gap by introducing \dsl, a declarative multi-domain scenario specification language and \approach, a framework for automatically translating \dsl scenario descriptions into high-fidelity simulations. 
%that automatically generates scenarios from these declarative specifications and executes them in high-fidelity simulators.
%  them as multi-agent plans 
\dsl enables the specification of cooperative scenarios
% involving heterogeneous agents operating 
in three-dimensional environments by providing typed agents, domain-specific actions, and heading-relative spatial relations to express mission objectives and constraints.
% ALESSIO: Is this central to the message?
% , including contact, to express mission objectives and constraints.
% We realize these specifications as executable simulations, 
\approach concretizes \dsl scenarios by generating motion plans, executing them through trajectory tracking in physically accurate simulations, and validating the resulting executions using runtime monitoring.
% qualitative and quantitative 
% to ensure they satisfy the scenario specifications. 
% fulfill constraints, maybe?
%
% ALESSIO: This is a technicality unless we show that we use it to do something, e.g., repair.
% In particular, quantitative verdicts identify violated constraints and measure the extent of their violation.

% We implement \approach in a physics-accurate simulator and 
We illustrate \dsl and \approach by generating seven multi-domain scenarios across five environments.
% and evaluate \approach by simulating them in a physics-accurate simulator 
% across five environments.
%
% ALESSIO: We should be more concrete on the achieved results?
%
% The experiments demonstrate the execution and monitoring of multi-domain scenarios, including the reuse of a single specification across different environments. 
% We further investigate the influence of target-vehicle behavior on the ability of an agent to maintain specified spatial relations, and show how quantitative monitoring can be used to identify constraining conditions and analyze specification tolerances without additional simulations.
Our experiments demonstrate \approach's ability to efficiently instantiate and execute valid multi-domain scenarios across different environments and planner configurations, enabling systematic evaluation of heterogeneous multi-agent autonomous systems without modifying the underlying scenario specifications.
% The problem solved here is not clear nor it was introduced...
% quantitative monitoring for identifying constraining conditions and analyzing specification tolerances without additional simulations.
\end{abstract}


\maketitle
\section{Introduction}

\begin{figure}[t]
\centering
\includegraphics[width=\columnwidth]{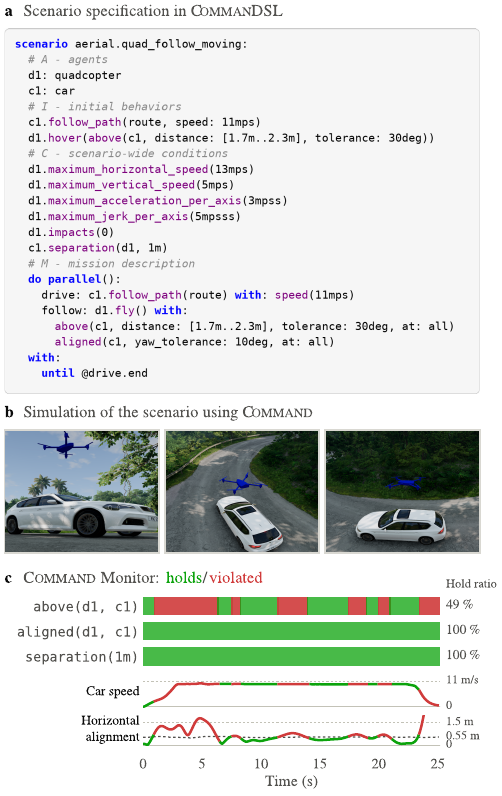}
\caption{\dsl{} can specify multi-agent missions, which \approach{} simulates and evaluates using Quantitative Monitors. (a) A drone must stay above a moving car, match its heading, with some tolerances, while maintaining a strict safe separation. (b) \approach{} binds the scenario to the simulator and executes it. (c) Checking the \dsl{} requirements against the simulated run, \approach{} pinpoints a limitation in the drone's tracking algorithm: alignment and separation hold throughout, but the drone falls behind and overshoots when the car accelerates or brakes, respectively.
}
\label{fig:intro}
\end{figure}

Consider a disaster-response mission that requires coordinated action between a drone and a ground vehicle to survey an affected area, such as maintaining the drone
% a prescribed relative position
above the moving vehicle while the vehicle navigates around obstacles (Figure~\ref{fig:intro}).

Validating such a mission in the real world is dangerous, expensive, and difficult to reproduce~\cite{DBLP:conf/cain/ChowdhuryC23}.
\emph{Scenario-based testing}~(SBT) in simulation provides a principled alternative: the system under test (SUT) is exposed to representative and potentially critical situations in simulation, enabling safe exploration of high-risk situations and controlled variation of environmental factors. 

Applying SBT to multi-domain autonomous systems raises two challenges.
%\cristi{The first challenge below makes some incorrect claims, e.g. OpenScenario is limited to 2-D. I replaced it.}
%First, many scenario languages (e.g., those in the ASAM OpenX family) are designed around automotive assumptions. Thus, they natively model concepts such as roads, lanes, and traffic rules, but are limited to two-dimensional motion, which does not transfer directly to aerial and maritime domains.
First, although ASAM Openscenario DSL supports three-dimensional representations and extensible actors and actions, its standardized domain model primarily targets on-road driving~\cite{asam_openscenario_dsl_2026,osextendingdm}. Specifying cooperative missions involving aerial, ground, and maritime agents therefore requires additional domain-specific abstractions for their behaviors, spatial relations, and interactions, together with corresponding executable bindings.
% , or cooperative ground--air interactions.
% ALESSIO: a bit unclear what's the point/challenge here? Is the oracle/properties to check or something else?
The second challenge concerns the validation objective itself. In multi-domain applications, the objective is often collective rather than ego-(vehicle)-centric. 
% ALESSIO: not clear how this is linked to the previous arguments
% To address it, a multi-domain system requires three-dimensional spatial reasoning, heterogeneous agent models, operation in unstructured environments, and mission descriptions that compose tasks and inter-agent constraints. 

We address these challenges with \dsl, a declarative multi-domain scenario language inspired by OpenSCENARIO DSL. \dsl introduces \emph{typed agents} to  model actors operating in different domains, several \emph{actions} to describe actors' intended behavior, and three-dimensional \emph{spatial relations} to allow reasoning beyond planar movements.
%ALESSIO: Technicality: defined relative to the position and heading of other agents.
Following the declarative paradigm, actions carry spatial constraints and can be organized serially and in parallel, allowing complex missions to be composed of simpler scenarios. Furthermore, using spatial relations, we can express mission-level objectives such as ``coordinating formations'', ``establishing contact with another agent``, or ``maintaining a prescribed position relative to a moving target'' (as illustrated in Figure~\ref{fig:intro}).
%

% \alessio{I am not sure about the following. What is the message? They the can or require an approach to instantiate them?}
% Furthermore, because declarative scenario specifications are loosely coupled with the simulation environments and the algorithms executing them, they can be developed independently and instantiate

% ALESSIO: This paragraph needs some love:
Because declarative specifications are agnostic to the simulation environments and the algorithms that execute them, instantiating them into concrete scenarios requires an approach that parses the specifications to extract the constraints defining the scenarios, implements them in executable simulations, and validates that the simulations satisfy the specifications and associated constraints~\cite{bartocci2026roadlogic}.
%
% ALESSIO: As far as I can tell, we do not always conform to specification but have a way to accurately measure that?

We address these issues by (1) developing \approach, a framework that instantiates \dsl scenarios as executable simulations, and (2) equipping \dsl with quantitative monitors that assess the resulting executions.
\approach is a multi-agent planning and simulation framework that takes \dsl scenarios and instantiates them as executable simulations. It binds symbolic mission elements from the specifications to concrete simulation environments, generates motion plans to control the actors taking part in the scenario, and executes them through closed-loop trajectory tracking.
\approach is configurable. Maps, planning, and tracking components can be changed to create different variants of the same \dsl scenario, enabling testers to stress the SUT under many conditions, a prerequisite for effective testing~\cite{fremont2019scenic}.
% specification using different planners, trackers, and environment bindings.
%
% Quantitative semantics characterize how well concrete behaviors, such as those observed during multi-domain simulations, satisfy or violate given properties. 
The quantitative monitors evaluate whether the resulting behavior achieves the overall mission objectives and quantify the frequency and magnitude of violations,
% of individual temporal and spatial constraints. By identifying when and why these violations occur,
thereby providing a more nuanced assessment of simulation conformance to the scenario specification.
% and enables ranking alternative implementations of the same mission.
We leverage them to \emph{validate} generated scenarios by assessing whether and how much the generated Non-Playable Characters (NPCs) adhere to the scenario specifications, and to serve as \emph{test oracles} by identifying SUT behaviors that violate safety constraints.
% independently of the planning and control algorithms.
% We employ in practice qualitative and quantitative monitors to assess the conformance of observed behavior to the scenario specification.
% thereby establishing a formal connection between the declarative mission and its observed execution.
% , and enables the identification of violated constraints independently of the planning and control algorithms.

We implemented \approach in BeamNG.tech~\cite{beamng_tech}, a soft-body physics photorealistic simulator, and evaluated it on seven scenarios involving drones, cars, and ships across five maps (see Figure~\ref{fig:maps}).
The experiments demonstrate mission execution involving navigation, cooperative motion, formation changes, and contact with moving agents across different configurations, and illustrate the application of \approach for testing and analysis of an unmanned aerial system tasked with following a ground vehicle.

We summarize the main contributions as follows:
\begin{itemize}
    \item \textbf{A declarative multi-domain scenario language with compositional semantics.}
    We define novel spatial and contact predicates, temporally scoped action constraints, and qualitative and quantitative trace semantics (Section~\ref{sec:msdl}).
    % ALESSIO: Not clear...
    % \item \textbf{A modular execution and monitoring pipeline.}
    % We separate environment binding, action coordination, planning, tracking, and simulator interfaces, and connect their execution to independent monitoring of the declared constraints (Section~\ref{sec:methodology}).
    \item \textbf{A modular execution and monitoring pipeline.}
    We design a novel, configurable platform to instantiate \dsl scenarios and monitor their executions against specification-derived constraints (Section~\ref{sec:methodology}).    
    \item \textbf{An empirical evaluation.}
    % study of reuse, falsification, and diagnosis.}
    We evaluate \approach on seven scenarios across five environments, demonstrating its feasibility, generality, and usefulness for validating multi-domain autonomous systems (Section~\ref{sec:evaluation}).
    % demonstrating specifications reuse, exposes tracking limitations through variations in target behavior, and identifies decisive constraints by re-evaluating recorded traces under modified tolerances (Section~\ref{sec:evaluation}).
\end{itemize}

We will make the implementation public upon acceptance.

\section{Background and State of the Art} % Related work

%Scenarios describe situations in which a system under test is evaluated. 
%
%Combined with simulation, they enable autonomous systems to be tested under both nominal and critical conditions.
%
%Scenario-based testing relies on \emph{scenario languages} to specify intended behavior and execution conditions, \emph{scenario generators} to instantiate scenarios as simulations, 
% ALESSIO: Unclear whar are "predefined objectives"
% that satisfy predefined objectives,
%and \emph{simulators} to execute them.

\subsection{Scenario Languages}
Most established scenario languages originate in autonomous driving, where scenarios describe road networks, traffic participants (NPCs), and their maneuvers. They differ mainly in how they specify and instantiate behavior.
\emph{Imperative} languages, including OpenSCENARIO XML~\cite{asam_openscenario_xml_2026}, GeoScenario~\cite{queiroz2019geoscenario}, CommonRoad~\cite{althoff2017commonroad}, and Paracosm~\cite{majumdar2021paracosm}, describe concrete agent behaviors and execution conditions.
\emph{Probabilistic} languages, such as Scenic~\cite{vin2023scenic3}, define distributions over scenario parameters subject to constraints, from which valid scenarios are sampled.
\emph{Declarative} languages, such as OpenSCENARIO DSL~\cite{asam_openscenario_dsl_2026}, specify desired behaviors through goals, actions, and constraints without prescribing how they are realized. Executing such specifications requires generating concrete agent behaviors, as demonstrated by RoadLogic~\cite{bartocci2026roadlogic}.
% , which combines planning and runtime monitoring.

Scenario languages also extend beyond autonomous driving. Scenic has been applied to several domains, individually: it generates rubble fields for a Mars rover navigating in Webots~\cite{fremont2022scenic}, specifies runway conditions for testing an aircraft taxiing system in the X-Plane flight simulator~\cite{fremont2020taxiing},
generates maritime scenarios for testing autonomous surface vehicles~\cite{frey2025asv},
and, in its third version, models three-dimensional environments for robotic scenarios~\cite{vin2023scenic3}. To the best of our knowledge, however, these modalities have not been combined into a single specification and execution framework, and each application involves agents of one type. Scenario Execution for Robotics~\cite{pasch2024scenarioexecutionroboticsgeneric} uses OpenSCENARIO DSL and behavior trees to execute robotic missions. These approaches establish the applicability of scenario languages to robotics, but offer different mechanisms for specification and execution, and none of them specifies cooperative missions across domains.

\dsl extends declarative scenario specifications to cooperative multi-domain missions involving heterogeneous agents and 3D spatial constraints. Together with \approach, it connects these specifications to multi-agent planning, simulation execution, and quantitative monitoring.

\begin{table}[bh]
\centering
\caption{Comparison of scenario specification and execution approaches. \ding{51}: documented capability. $\lozenge$: offers general constructs for extensions. --: not capable.}
\label{tab:comparison}
\footnotesize
\setlength{\tabcolsep}{2pt}
\renewcommand{\arraystretch}{1.12}
\begin{tabular}{@{}lccccc@{}}
    \toprule
    \textbf{Approach} &
    \shortstack{\textbf{Multi-}\\\textbf{domain}\\\textbf{agents}} &
    \shortstack{\textbf{Decl.}\\\textbf{missions}} &
    \shortstack{\textbf{Relative}\\\textbf{3D}\\\textbf{predicates}} &
    \shortstack{\textbf{Plan}\\\textbf{synthesis}} &
    \shortstack{\textbf{Quant.}\\\textbf{spatial}\\\textbf{verdicts}} \\
    \midrule
    OpenSCENARIO DSL~\cite{asam_openscenario_dsl_2026}
        & $\lozenge$ & \ding{51} & $\lozenge$ & -- & -- \\
    Scenic 3~\cite{vin2023scenic3}
        & \ding{51} & $\lozenge$ & \ding{51} & -- & -- \\
    Scenario Execution~\cite{pasch2024scenarioexecutionroboticsgeneric}
        & \ding{51} & \ding{51} & $\lozenge$ & -- & -- \\
    RoadLogic~\cite{bartocci2026roadlogic}
        & -- & \ding{51} & $\lozenge$ & \ding{51} & -- \\
    \midrule
    \textbf{\dsl{} + \approach{}}
        & \ding{51} & \ding{51} & \ding{51}
        & \ding{51} & \ding{51} \\
    \bottomrule
\end{tabular}
\end{table}

Table~\ref{tab:comparison} compares the approaches along five capabilities relevant to cooperative multi-domain missions. Existing frameworks support several of these capabilities individually: Scenic provides three-dimensional probabilistic scenarios, Scenario Execution supports robotic execution, and RoadLogic connects declarative specifications to plan synthesis. \dsl{} and \approach{} bring these capabilities together through a declarative multi-domain language, quantitative semantics for spatial constraints, and a specification-driven planning and execution framework.

\subsection{Spatial Relations and Monitoring}
Spatial reasoning provides established abstractions for describing relations between objects. Block Algebra~\cite{balbiani2002new} combines Allen's interval relations~\cite{allen1983maintaining} across spatial dimensions, while RCC8~\cite{randell1992spatial} captures topological relations, such as contact between regions. Building on these foundations, we define quantitative, heading-relative spatial relations between moving agents in three dimensions. This enables constraints such as \emph{behind} or \emph{above} to be interpreted relative to an agent's orientation rather than fixed world coordinates.

To evaluate these relations during execution, we build on quantitative runtime verification~\cite{bartocci2018monitoring,deshmukh2017robust,jaksic2018algebraic}. 
The latter supports Boolean and min--max interpretations 
% ALESSIO: Automaton never introduced.
%of the same automaton, 
that we use to evaluate constraint satisfaction and violation magnitude. 
Unlike SSTL~\cite{nenzi2015sstl} and STREL~\cite{bartocci2017strel}, which reason over spatial graphs, our semantics evaluates metric relations between moving agents. We also draw on robotic mission patterns~\cite{menghi2021patterns}, extending serial and parallel action composition with spatial constraints and quantitative verdicts.

\subsection{Simulation and Falsification}
Scenarios must be instantiated into simulations to perform  testing.
Some simulators focus on specific domains: MetaDrive~\cite{li2023metadrive} and CARLA~\cite{Dosovitskiy17} on the automotive domain, NVIDIA Isaac Sim~\cite{nvidiaissacsim} and Gazebo~\cite{koenig2004gazebo} on robotics, AirSim~\cite{shah2018airsim} on drones; others, like Webots~\cite{Webots04} and BeamNG.tech~\cite{beamng_tech}, target multiple domains.
We use BeamNG.tech as our backend because it is a photorealistic simulator that supports accurate soft-body physics.
Most simulators focus on perception and control,
and many do not offer declarative languages for scenario specification.
\approach provides end-to-end scenario specification, execution, and monitoring.
% ALESSIO: Why does this matter here?
% Unlike drone simulators such as AirSim~\cite{shah2018airsim}, which focus on perception and control, we provide end-to-end scenario specification, execution, and monitoring using BeamNG.tech~\cite{beamng_tech}.
% as simulation backend.

Simulators can be invoked by falsification tools like Breach~\cite{donze2010breach}, S-TaLiRo~\cite{annapureddy2011staliro}, and VerifAI~\cite{dreossi2019verifai}, that search for inputs that cause the SUT to violate its specification. 
We explore parameter variations through sweeps and sampling rather than optimization. We will investigate how to leverage our quantitative monitors to drive scenario optimization in future work.

\section{The \dsl{} Specification Language}
\label{sec:msdl}
%
% We introduce \dsl{} as a declarative multi-domain scenario specification language for heterogeneous autonomous systems operating in both structured and unstructured enviroFnments. 
\dsl is a declarative specification language to describe multi-domain scenarios. It provides abstractions for specifying cooperative missions involving agents from different domains through typed agents, three-dimensional spatial relations expressed from the agents' point of view,
%relative to agents' heading,
domain-specific actions and constraints, % ALESSIO: Unclear what relation-constrained means
and compositional operators to build complex scenarios.
% that can be composed serially and in parallel.
%
To promote compatibility with established standards, facilitate adoption, and leverage existing tooling support, \dsl builds upon ASAM OpenSCENARIO DSL, which provides well-defined extension points (\texttt{actor}, \texttt{action}, \texttt{modifier}, and SI units)~\cite{osextendingdm}.
% to introduce these multi-domain abstractions.
% By preserving the compatibility with the OpenSCENARIO DSL grammar, allowing both the \dsl{} library and its scenario specifications to be parsed using standard tooling, while extending the language's scope beyond road-centric scenarios to heterogeneous missions in diverse environments.

\subsection{Abstract Syntax and Trace Semantics}
\label{sec:semantics}
Let $\mathcal{A}$ be a set of agent identifiers, $\mathcal{T}$ a set of agent types (e.g., car, ship, and quadcopter), and $\mathcal{P}$ a set of state, describing kinetic constraints on single agents as well as predicates spatial relations between pairs of agents. We consider nine spatial relations: \emph{ahead}, \emph{behind}, \emph{left}, \emph{right}, \emph{above}, and \emph{below} specify the relative position of one agent with respect to another, using directional cones and distance bounds (see~Figure~\ref{fig:relations}); \emph{aligned} constrains the relative heading of two agents, whereas \emph{contact} requires their spatial boundaries to touch within a given tolerance. Finally, \emph{cling} combines contact with a prescribed relative position, allowing one agent to remain attached to a designated side of another.
Horizontal directional relations are defined relative to the reference agent's heading, whereas vertical relations are defined relative to gravity.

A scenario is a tuple
\[
S=(A,I,C,M), 
\]
where $A\subseteq\mathcal{A}$ is a finite set of typed agents;
% \alessio{Does I contain predicates of ONLY one agent?}
%$I$ contains the initial behaviors of the agents, atomic behaviors $a.\operatorname{op}(\vec v)[\Gamma]$ with $\operatorname{op}\in\{\operatorname{parked},\operatorname{driving},\operatorname{hovering},\operatorname{landed}\}$, whose parameters and predicates, namely an agent's position and heading, its position relative to another agent, and its driving speed, constrain the initial configuration; $C$ contains scenario-wide conditions, predicates that every configuration of the trace must satisfy, namely the motion limits declared for each agent, the absence of impacts, and a minimum distance
%% separation
%between agents; and $M$ is a mission.
$I$ contains initial-behavior declarations of the form $a.\operatorname{op}(\vec v)[\Gamma]$.
Such declarations constrain the initial configuration through the operation's initial-state requirements and the associated predicates, without prescribing how the initial configuration is obtained.
For example, they may specify an agent's initial position, heading, speed, or position relative to another agent.
$C$ contains scenario-wide conditions that every configuration of the trace must satisfy, including motion limits, the absence of impacts, and minimum separation between agents; and $M$ is a mission.

The abstract syntax of a mission $M$ is
\begin{equation*}
\label{eq:syntax}
\begin{aligned}
M &::= B
   \mid M;M
   \mid M~||~M
   \mid M \cup M
   \mid M[\Delta]
   \mid M \; \textsf{until} \; e,
\\
B &::= b : a.\operatorname{op}(\vec v)[\Gamma],
\\
e &::= @b.\textsf{end}
\\
\Gamma &::= \{(p,K)\}^{*},
\\
K &::= \operatorname{start}
   \mid \operatorname{end}
   \mid \operatorname{all},
\end{aligned}
\end{equation*}
where $a\in A$, $p\in\mathcal{P}$, and
$b$ is a label for the atomic behavior $\operatorname{op}$ 
(e.g., drive, follow path, hover, or land) parameterized by $\vec v$ and constrained by $\Gamma$, a set of state predicates (e.g. velocity, 
acceleration and spatial constraints) with
temporal scopes. A temporal scope $K$ specifies whether a predicate $p$ must hold at the beginning, at the end, or throughout the execution of a behavior. An event $e$ denotes 
the end of the atomic behavior $B$.
Duration constraints $\Delta \subseteq \mathbb{R}_{\geq 0}$ restrict mission or sub-mission to specified intervals of time.
Sequential composition $M_1;M_2$ requires $M_1$
to precede $M_2$. Parallel composition
$M_1~||~M_2$ executes
the two branches concurrently, while $M_1 \cup M_2$ defines 
a choice between the two branches.
% when the designated branch $k$ completes.

\paragraph{Traces.}
The physical state $s_{a}$ of an agent $a \in \mathcal{A}$ includes position $\position(a) = (x_a, y_a, z_a) \in\R^3$, linear motion (velocity $(v_x, v_y, v_z)$ and acceleration $(\dot{v}_x, \dot{v}_y, \dot{v}_z))$), angular motion (angular velocity $(\omega_x, \omega_y, \omega_z)$ and angular acceleration $(\dot{\omega}_x, \dot{\omega}_y, \dot{\omega}_z))$), its orientation $\orientation(a)=(\psi,\theta,\varphi)$ given by the Tait--Bryan angles yaw, pitch, and roll (ISO~8855, with axes $X$ forward, $Y$ left, and $Z$ up in the body frame), and its bounding box of length, width, and height $(l_a,w_a,h_a)$. We write $R(a)$ for the rotation matrix of $\orientation(a)$. We denote the joint physical state of all agents by $s$. The extended state $x$ consists of the joint physical state $s$ and a (possibly empty) set of execution events $E \subseteq \mathcal{E}$, where $\mathcal{E}$ denotes the set of all possible events. We observer that execution events are generated by the scenario executor and recorded in the extended state. In particular, the event \(@b.\mathrm{end}\) marks the operational completion of the atomic behavior labeled \(b\), independently of whether its associated constraints are satisfied. 
We denote by $x[s]$ the projection of $x$ to its physical state $s$ and by $x[E]$ the projection to its associated events. 
We denote the state space of the agents in $A$ by $\mathcal{X}_A$. We assume that the state of the agents is sampled at a regular time interval $T$. 
Thus, we define a finite trace as a sequence
\[
\tau=x_0x_1 \cdots x_N
\in\mathcal{X}_A^{+},
\]
where $x_i$ is the joint configuration of all
agents at discrete time $iT$. 
%
%For a spatial predicate $p\in\mathcal{P}$,
%we write $x\models p$ if $p$ holds in
%configuration $x$.
%
We denote by $\tau[i:j]$ the trace segment
$x_i\cdots x_j$, for $0\le i\le j\le N$. 
We denote by $\dur(\tau) = (j-i)T$ the duration of the trace (segment) $\tau = x_ix_{i+1} \cdots x_j$, and by $\operatorname{first}(\tau) = i$ and $\operatorname{last}(\tau) = j$ its first and the last index.

%\alessio{DONE Does this listing correspond to the DSL in Figure~\ref{fig:intro}? Would it be cool if it did...}
\begin{example}
\label{exa:quadcopter}
Listing~\ref{lst:follow} shows a \dsl{} scenario of a drone following a car, with the following abstract syntax:

\[
\begin{aligned}
A ={}&
\{(\mathit{d1}, \mathit{quadcopter}),
  (\mathit{c1}, \mathit{car})\},
\\
I ={}&
\left\{
\begin{aligned}
&\mathit{c1}.\operatorname{follow\_path}
  (\mathit{route}, 11\,\mathrm{m/s})[\emptyset],\\
&\mathit{d1}.\operatorname{hover}()
  \bigl[\{
  (\operatorname{above}(\mathit{d1},\mathit{c1},
  [1.7,2.3]\,\mathrm{m},\nicefrac{\pi}{6}),
  \mathrm{start})
  \}\bigr]
\end{aligned}
\right\},
\\
C ={}&
\left\{
\begin{aligned}
&\operatorname{speed}_{x,y}(\mathit{d1})
    \leq 13\,\mathrm{m/s},\\
&|\dot z_{\mathit{d1}}|
    \leq 5\,\mathrm{m/s},\\
&\|\ddot{\mathbf p}_{\mathit{d1}}\|_\infty
    \leq 3\,\mathrm{m/s^2},\\
&\|\dddot{\mathbf p}_{\mathit{d1}}\|_\infty
    \leq 5\,\mathrm{m/s^3},\\
&\operatorname{impact}(\mathit{d1})=0,\\
&\operatorname{sep}(\mathit{d1},\mathit{c1})
    \geq 1\,\mathrm{m}
\end{aligned}
\right\},
\\
M_1 ={}&
\mathit{b1} : \mathit{c1}.\operatorname{follow\_path}
(\mathit{route},11\,\mathrm{m/s})[\emptyset],
\\
M_2 ={}&
\mathit{b2} : \mathit{d1}.\operatorname{fly}()[\Gamma_2],
\\
M ={}& (M_1 \parallel M_2) \; \textsf{until} \; @\mathit{b1}.\textit{end},
\\
\Gamma_2 ={}&
\left\{
\begin{aligned}
&(\operatorname{above}(\mathit{d1},\mathit{c1},
  [1.7,2.3]\,\mathrm{m},\nicefrac{\pi}{6}),
  \mathrm{all}),\\
&(\operatorname{aligned}(\mathit{d1},\mathit{c1},
  \nicefrac{\pi}{18}),\mathrm{all})
\end{aligned}
\right\}.
\end{aligned}
\]

The scenario consists of two agents, a quadcopter $d_1$ and a car $c_1$. The quadcopter $d_1$ is initialized to a hovering behavior with its position between $1.7 m$ and $2.3 m$ above $c_1$, with tolerance of $30$ degrees. The car is initialized to the follow-path driving behavior with the target speed of $11 mps$. We observe that the scenario does not specify how these initial conditions can be met in the specific simulation environment.

The quadcopter must comply throughout the scenario to the following global constraints: maximum horizontal speed below $13 mps$, maximum vertical speed below $5 mps$, maximum acceleration per axis below $3 mps^2$ and maximum jerk per axis below $5 mps^3$. In addition, the quadcopter is not allowed to have contacts with any obstacle in the environment and must maintain a minimum distance of $1 m$ from the car.

The mission consists of the car driving and following the path (route) with target speed of $11 mps$, while the quadcopter flies $1.7 m$ to $2.3 m$ above the car with tolerance of $30$ degrees, while remaining aligned to the car with the yaw tolerance of $10$ degrees. The scenario ends when the car stops.

%that the binding translates to waypoints (Section~\ref{sec:methodology}). 
%\alessio{DONE Unclear. Why maintain has a different font? Larisa: typewriter is the keyword in the listing, the operator font is the abstract syntax. Rewrote the sentence to say that and to explain why maintain() has no argument in the tuple.}

%The listing and the tuple write the same action in two ways. In the listing, the relation is the argument of \texttt{maintain}. In the abstract syntax we move it into $\Gamma_2$ with scope $\operatorname{all}$, next to the \emph{aligned} constraint, so that $\operatorname{maintain}()$ takes no argument and every action has the same shape $a.\operatorname{op}(\vec v)[\Gamma]$. This is why the two spellings differ: typewriter font marks a keyword of the listing, the operator font marks its counterpart in the abstract syntax.

\begin{lstlisting}[float=tbh,basicstyle=\footnotesize\ttfamily,language=MDSL,
caption={The car-following scenario.},label={lst:follow}]
import commandsl
scenario aerial.quad_follow_moving:
  # A - agents
  d1: quadcopter
  c1: car
  # I - initial behaviors
  c1.follow_path(route, speed: 11mps)
  d1.hover(above(c1,
      distance:[1.7m..2.3m],
      tolerance: 30deg))
  # C - scenario-wide conditions
  d1.maximum_horizontal_speed(13mps)
  d1.maximum_vertical_speed(5mps)
  d1.maximum_acceleration_per_axis(3mpss)
  d1.maximum_jerk_per_axis(5mpsss)
  d1.impacts(0)
  c1.separation(d1, 1m)
  # M - mission description      
  do parallel():
    drive: c1.follow_path(route) 
      with: speed(11mps)
    follow: d1.fly() 
      with: above(c1,
        distance: [1.7m..2.3m],
        tolerance: 30deg, at: all) 
      with: aligned(c1, 
        yaw_tolerance: 10deg, at: all)
  with:
    until @drive.end
\end{lstlisting}
\end{example}

%\begin{lstlisting}[float=tbh,basicstyle=\ttfamily,language=MDSL,
%caption={The car-following scenario.},label={lst:follow}]
%import commandsl
%scenario aerial.quad_follow_moving:
%  d1: quadcopter
%  c1: car
%  d1.maximum_horizontal_speed(13mps)
%  d1.maximum_vertical_speed(5mps)
%  d1.maximum_acceleration_per_axis(3mpss)
%  d1.maximum_jerk_per_axis(5mpsss)
%  c1.driving(route, speed: 11mps)
%  d1.hovering(above(c1,
%      distance:[1.7m..2.3m],
%      tolerance: 30deg))
%  do parallel():
%    drive: c1.follow_path(route) with:
%      speed(11mps)
%    follow: d1.maintain(above(c1,
%          distance: [1.7m..2.3m],
%          tolerance: 30deg)) with:
%      aligned(c1, yaw_tolerance: 10deg,
%          at: all_times)
%  with:
%    until @drive.end
%  impacts(0)
%  separation(1m)
%\end{lstlisting}
%\end{example}

%\michele{DONE I think actions (drive, hover) should be expressed as operations rather than global constraints. Also, why maintain instead of keep (which was already used in RoadLogic)?
%We can leave it like this since it's late, but let's think about it. Larisa: initial behaviors are now operations in $I$. keep is OSC DSL's attribute constraint, not an action, and it cannot take a spatial relation. maintain is the action the planner executes.
%Michele: I meant that initial behaviors should not exist at all, and they should simply be inside do parallel. But, again, let's keep it like this.}

\paragraph{Qualitative semantics.}
The semantics of a mission $M$ is a language of traces satisfying its behavioral and spatial constraints:
\[
\mathcal{L}(M)\subseteq\mathcal{X}_A^{+}
\]

Given a predicate $p \in \mathcal{P}$ and a state $x \in \mathcal{X}_A$, we denote by $x \models p$ the satisfaction of $p$ by $x$.
A predicate $p$ can be defined over an agent state or over a spatial relation between two agents.
Spatial relations are evaluated at a \emph{reference point} that depends on the type of the agent (a drone's bottom center; a car's or ship's top center), so that a drone ``above'' a car is measured from its skids to the roof, which is the quantity a landing controller acts on. 
$\vvector{d}(a,a')=\position(a')-\position(a)$ denotes the displacement of $a'$ from $a$; we write $\intv{d}=[d_{\min},d_{\max}]$ for a compact interval and $\langle\cdot,\cdot\rangle$ for the inner product.
A \emph{relative position} places agent $a'$ in a conical region with vertex at $\position(a)$, as illustrated in Figure~\ref{fig:relations}. Two angles $\alpha$ and $\beta$ set the azimuth and elevation of the cone axis in the body frame of $a$, the aperture $\omega$ sets the width of the cone (default $\pi$, a half-space), and a distance interval $\intv{d}$ bounds the distance between the two agents. Formally, a relative position predicate is defined as
\[
\relpos(a', a, \alpha, \beta, \omega, \intv{d})
\iff
r \in \intv{d}
\land
\bigl\langle \vvector{d}(a, a'),\, R(a)\, \vvector{a}_{\alpha\beta} \bigr\rangle \geq r \cos\tfrac{\omega}{2},
\]
where $r=\|\vvector{d}(a,a')\|$ and $\vvector{a}_{\alpha\beta}=(\cos\beta\cos\alpha,\ \cos\beta\sin\alpha,\ \sin\beta)^\top$ is the unit axis of the cone. Decomposing the orientation into yaw, pitch, and roll makes the heading, elevation, and bank of the reference agent independently readable in a specification. The cone axis turns with the full attitude of $a$, which is the intended reading for the horizontal relations but not for the vertical ones: a drone that hovers above a pitching deck or a car on a slope should hold its position against gravity rather than along the tilted normal of the reference body.
Thus, we define the \emph{gravity-relative} variant $\relpos^{g}$, in which the axis is in the world frame, i.e., identity replaces $R(a)$.
% we replace $R(a)$ with the identity.

%Both coincide for a level reference agent.
The named relations fix the axis: $\operatorname{ahead}$, $\operatorname{behind}$, $\operatorname{left}$, and $\operatorname{right}$ set $(\alpha,\beta)$ to $(0,0)$, $(\pi,0)$, $(\tfrac{\pi}{2},0)$, and $(-\tfrac{\pi}{2},0)$ in $\relpos$, and $\operatorname{above}$ and $\operatorname{below}$ set $\beta$ to $\pm\tfrac{\pi}{2}$ in $\relpos^{g}$, each with the distance interval $\intv{d}$ and aperture $\omega$ of the relation.
An arbitrary direction, for example, the position behind and to the right of a car, is written directly with $\relpos$.
Furthermore, the relation $\operatorname{aligned}(a',a,\Delta\psi)$ requires the yaw of $a'$ to be within $\Delta\psi$ of the yaw of $a$.

\tikzset{relfig/.style={scale=0.8, font=\scriptsize},
  region/.style={fill=blue!14, draw=blue!60!black, line width=0.4pt},
  agent/.style={draw=black!70, fill=white, line width=0.5pt, rounded corners=0.6pt, inner sep=0pt},
  drone/.style={draw=blue!60!black, fill=blue!60!black, inner sep=0pt, minimum size=4.5pt},
  dim/.style={|<->|, line width=0.3pt, black!60},
  ax/.style={-{Latex[length=1.2mm]}, line width=0.4pt, black!60}}

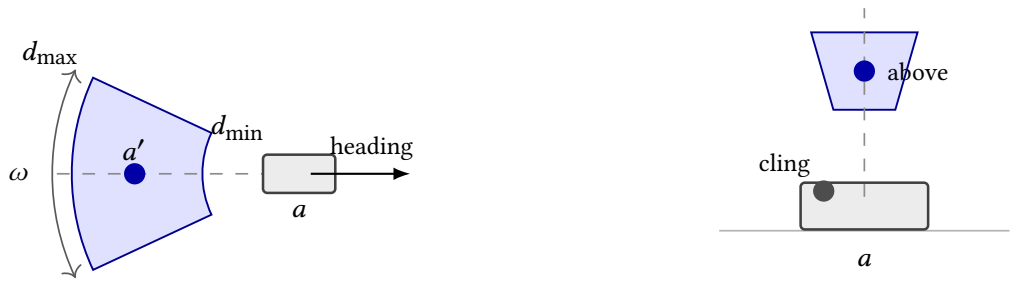
\begin{figure}[t]
\centering
\tikzset{
  relregion/.style={
    fill=blue!12,
    draw=blue!55!black,
    line width=0.45pt
  },
  refagent/.style={
    draw=black!75,
    fill=gray!15,
    rounded corners=1pt,
    line width=0.6pt
  },
  targetagent/.style={
    circle,
    fill=blue!65!black,
    inner sep=0pt,
    minimum size=5pt
  },
  relarrow/.style={
    -{Latex[length=1.4mm]},
    line width=0.5pt
  }
}

% (a) Behind
\begin{subfigure}[b]{0.49\columnwidth}
\centering
\scalebox{0.8}{%
\begin{tikzpicture}[scale=0.8,font=\scriptsize]

  % Valid annular sector behind the car
  \path[relregion]
    (155:1.0) -- (155:2.35)
    arc[start angle=155,end angle=205,radius=2.35]
    -- (205:1.0)
    arc[start angle=205,end angle=155,radius=1.0]
    -- cycle;

  % Cone centerline
  \draw[dashed,black!45] (0,0) -- (180:2.55);

  % Reference car
  \node[refagent,
        minimum width=17pt,
        minimum height=9pt] at (0,0) {};
  \node[below] at (0,-0.18) {$a$};

  % Heading
  \draw[relarrow] (0.12,0) -- (1.15,0);
  \node[above] at (0.75,0) {heading};

  % Target drone
  \node[targetagent] at (180:1.7) {};
  \node[above] at (180:1.7) {$a'$};

  % Distance bounds
  \node[above left] at (135:.3) {$d_{\min}$};
  \node[above left] at (155:2.35) {$d_{\max}$};

  % Aperture
  \draw[<->,black!65]
    (155:2.55)
    arc[start angle=155,end angle=205,radius=2.55];
  \node[left] at (-2.65,0) {$\omega$};

\end{tikzpicture}
}
\caption{$\operatorname{behind}(a',a)$}
\end{subfigure}
\hfill
% (b) Above and cling
\begin{subfigure}[b]{0.49\columnwidth}
\centering
\scalebox{0.8}{%
\begin{tikzpicture}[scale=0.8,font=\scriptsize]

  % Ground
  \draw[black!30] (-1.5,0) -- (1.5,0);

  % Reference car
  \node[refagent,
        minimum width=30pt,
        minimum height=11pt,
        anchor=south] at (0,0) {};
  \node[below] at (0,-0.1) {$a$};

  % Valid region above
  \path[relregion]
    (-0.32,1.25) -- (-0.55,2.05)
    -- (0.55,2.05) -- (0.32,1.25)
    -- cycle;

  % Vertical centerline
  \draw[dashed,black!45]
    (0,0.35) -- (0,2.3);

  % Hovering drone
  \node[targetagent] at (0,1.65) {};
  \node[right] at (0.1,1.65) {above};

  % Contact drone
  \node[targetagent,fill=black!70]
    at (-0.42,0.41) {};
  \node[above left] at (-0.42,0.41)
    {cling};

\end{tikzpicture}
}
\caption{$\operatorname{above}$ and $\operatorname{cling}$}
\end{subfigure}

\caption{Spatial relations between agents. (a) The \emph{behind} relation constrains $a'$ to a heading-relative region with distance bounds $[d_{\min},d_{\max}]$ and aperture $\omega$. (b) The \emph{above} relation uses the vertical world direction, while \emph{cling} additionally requires contact with the reference agent.}
\label{fig:relations}
\end{figure}

Multi-domain missions also need contact, which lies outside the vocabulary of road scenarios. The \emph{cling} relation states that an agent $a'$ rests on the face of another agent $a$ that the direction $(\alpha,\beta)$ selects, for instance, the roof of a car or the deck of a ship for $\beta=\frac{\pi}{2}$:
\[
\operatorname{cling}(a', a, \alpha, \beta, \omega)
\iff
\relpos^{c}(a', a, \alpha, \beta, \omega, [0, \infty))
\land
\contact_\delta(a, a'),
\]
where $\relpos^{c}$ is $\relpos$ with the cone vertex moved to the center of the box of $a$, so that the cone selects a face of the box, and $\contact_\delta(a,a')$ holds iff the bounding boxes of the two agents are externally connected in the sense of RCC8~\cite{randell1992spatial} up to a tolerance $\delta$, that is, iff they are separated by a gap or overlap by a penetration of at most $\delta$. For axis-aligned boxes, this decision reduces to block algebra~\cite{balbiani2002new} over the Allen relations~\cite{allen1983maintaining} of the boxes' projections, and for boxes rotated about the vertical axis it is decided by the separating-axis theorem~\cite{gottschalk1996obbtree}. Contact is decided on boxes rotated by the yaw of each agent, without pitch and roll, which suffices for the slopes and decks in our scenarios. We use $\delta=0.1$\,m, since the measured roof of a car is not flat and a simulated touchdown leaves a few centimeters of slack, whereas a deeper penetration, as in a crash into the deck, violates the predicate.

%An atomic behavior $a.\operatorname{op}(\vec v)[\Gamma]$ consists of a parameterized operation and a set of temporally scoped constraints. We abstract from the implementation of the operation and characterize its admissible behaviors by the trace language $\mathcal{L}(a.\operatorname{op}(\vec v)[\Gamma])$. A trace satisfies the atomic behavior if it belongs to this language and satisfies all constraints in $\Gamma$.

%We see an atomic action $a.\operatorname{op}(\vec v)[\Gamma]$ a parameterized black-box behavior generator $a.\operatorname{op}(\vec v)$ constrained by the set $\Gamma$ of temporal scopes. 
%We denote by $\mathcal{L}(a.\operatorname{op}(\vec v))$ the as the set of traces satisfying the operation's abstract behavioral requirements. A trace $\tau$ is defined as a valid atomic action behavior as follows: 

An atomic behavior $a.\operatorname{op}(\vec v)[\Gamma]$ consists of a parameterized operation $a.\operatorname{op}(\vec v)$ and a set $\Gamma$ of temporally scoped constraints. We abstract from the implementation of the operation and denote by $\mathcal{L}(a.\operatorname{op}(\vec v))$ the set of traces satisfying its abstract behavioral requirements.
A trace $\tau$ satisfies the atomic behavior if it satisfies the operation's requirements and all constraints in $\Gamma$:

\begin{equation}
\label{eq:atomic}
\begin{aligned}
\tau \models a.\operatorname{op}(\vec v)[\Gamma] &
\iff 
\tau \in \mathcal{L}(a.\operatorname{op}(\vec v)) \land \bigwedge_{(p,k) \in \Gamma} \tau \models (p,k) 
\end{aligned}
\end{equation}

This semantic interpretation of atomic actions allows to treat agent control as a black-box function without prescribing its internal behavior in the scenario specification.
Examples of atomic actions include \texttt{follow\_path}, \texttt{fly} and \texttt{hover}. 

%For an atomic action
%$B=a.\operatorname{op}(\vec v)[\Gamma]$,
%let $\mathcal{L}_{\operatorname{op}}(a,\vec v)$
%denote the traces admissible for its behavior.
%Then
%\begin{equation}
%\label{eq:atomic}
%\begin{aligned}
%\tau\models B
%\iff{}&
%\tau\in\mathcal{L}_{\operatorname{op}}(a,\vec v)
%\land
%\bigwedge_{(p,\kappa)\in\Gamma}
%\tau\models(p,\kappa).
%\end{aligned}
%\end{equation}

The temporal scopes are interpreted as
\begin{equation*}
\label{eq:scopes}
\begin{aligned}
&\tau\models(p,\operatorname{start})
&\iff &x_0\models p,
\\
&\tau\models(p,\operatorname{end})
&\iff &x_N\models p,
\\
&\tau\models(p,\operatorname{all})
&\iff &\forall t\in[0,N],\ x_t\models p.
\end{aligned}
\end{equation*}

To define the semantics of an event, we first introduce 
an \emph{event-index function} $\operatorname{events}_{e}(\tau)$ that gives the subset of indices in which the event $e$ occurs. Then, the interpretation of an event is
\begin{equation*}
\label{eq:scopes}
\begin{aligned}
&\tau\models M \; \textsf{until} \; e
&\iff &\tau\models M \land \min(\operatorname{events}_{e}(\tau)) = \operatorname{last}(\tau),
\end{aligned}
\end{equation*}
\noindent with $\min \emptyset = \infty$.

Sequential composition $M_1;M_2$, parallel composition $M_1~||~M_2$ and choice $M_1 \cup M_2$ are defined by
\begin{equation*}
\label{eq:composition-semantics}
\begin{aligned}
\tau \models M_1 ; M_2
&\iff \exists j \in [1,N] :
    \tau[0:j-1] \models M_1
    \land \tau[j:N] \models M_2, \\
\tau \models M_1 \parallel M_2
&\iff \tau \models M_1
    \land \tau \models M_2, \\
\tau \models M_1 \cup M_2
&\iff \tau \models M_1
    \lor \tau \models M_2.
\end{aligned}
\end{equation*}

Finally, the duration operation $M[\Delta]$ is defined by
\begin{equation*}
\begin{aligned}
\tau \models M[\Delta] 
&\iff \tau \models M \; \textrm{and} \; \dur(\tau) \in \Delta
\end{aligned}
\end{equation*}

The language of a scenario is
\begin{equation*}
\label{eq:scenario_language}
\begin{aligned}
\mathcal{L}(S)
=
\{\tau\mid{}&
x_0\models I
\land \tau\models M
\land
\forall t\in[0,N],\
x_t\models C\}.
\end{aligned}
\end{equation*}
Here $x_0\models I$ iff $x_0$ satisfies the parameters and the predicates of every initial behavior in $I$, for instance a driving speed of $11$\,m/s and the relation \emph{above} at the start.

A trace $\tau$ satisfies the scenario $S$ iff
$\tau\in\mathcal{L}(S)$.

\paragraph{Quantitative semantics} We also equip \dsl{} with a signed quantitative semantics. For a scenario $S$ and a finite trace
$\tau$, the robustness degree quantifies the satisfaction or violation of $S$
% the scenario
\[
\rho(S,\tau)\in\overline{\mathbb{R}},
\]
where $\overline{\mathbb{R}}=\mathbb{R}\cup\{-\infty,+\infty\}$.
Positive values indicate satisfaction with a nonzero margin, negative values indicate violation, and zero denotes a satisfaction boundary.

\emph{Atomic predicates.}
Each state predicate $p\in\mathcal{P}$ is
associated with a signed robustness function
\[
r_p:\mathcal{X}_A\rightarrow\mathbb{R},
\]
such that
\[
r_p(x)>0\Rightarrow x\models p,
\qquad
r_p(x)<0\Rightarrow x\not\models p.
\]
At the boundary $r_p(x)=0$, satisfaction follows
the convention adopted for the corresponding
closed state constraint.
For example, a minimum separation requirement $\operatorname{sep}(a,a')\ge d_{\min}$ has robustness $r_{\mathrm{sep}}(x)=\mathrm{sd}(a,a')-d_{\min}$, where $\mathrm{sd}$ is the signed clearance of the two bounding boxes, their gap when apart and minus their penetration depth when they overlap. 
Every atomic function is a signed margin of this kind: the distance from the reference point to the permitted region for a relative position, the angular margin to $\Delta\psi$ for alignment, with the yaw difference wrapped into $(-\pi,\pi]$, and the margin to $\delta$ for contact. Each function is divided by the tolerance of its condition, here $d_{\min}$, so that all atoms are dimensionless fractions of their own requirement and the minimum of a conjunction compares quantities of the same kind. 
%\alessio{DONE "compares like with like." might be too colloquial?}
% Section~\ref{sec:evaluation} reports robustness in these tolerance units.

% Alessio: Why should this be reported here? And why there's no correspective "union"?
% For conjunction, robustness is defined by
% \[
% r_{p_1\land p_2}(x)
% =
% \min\bigl(r_{p_1}(x),r_{p_2}(x)\bigr).
% \]

\emph{Atomic actions.}
For a trace $\tau=x_0\cdots x_N$,
the quantitative semantics of an atomic action is defined as
\begin{equation*}
\label{eq:quant_scopes}
\begin{aligned}
\rho(a.\operatorname{op}(\vec v)[\Gamma], \tau)
& = \begin{cases}
\min_{(p,k) \in \Gamma} \rho((p,k), \tau), & \text{if } \tau \in \mathcal{L}(a.\operatorname{op}(\vec v)),\\
-\infty, & \text{otherwise}.
\end{cases}
\end{aligned}
\end{equation*}

%\cristi{We need a refinement of $\rho$ when the set of constraints is empty $\Gamma = \emptyset$; the Example contains such a case. Maybe we can fix this with the following clarification:
%We adopt the convention $\min\emptyset=+\infty$.
%Thus, an atomic operation with no additional scoped constraints is admissible whenever its abstract behavioral requirements are satisfied; the empty constraint set introduces no finite robustness bound.
%}
We adopt the convention $\min\emptyset=+\infty$.
Thus, an atomic operation with no additional scoped constraints is admissible whenever its abstract behavioral requirements are satisfied; the empty constraint set introduces no finite robustness bound.

The robustness of a state predicate
with temporal scope is % $\kappa$ is
\begin{equation*}
\label{eq:quant_scopes}
\begin{aligned}
\rho((p,\operatorname{start}),\tau)
&=r_p(x_0),
\\
\rho((p,\operatorname{end}),\tau)
&=r_p(x_N),
\\
\rho((p,\operatorname{all}),\tau)
&=\min_{0\le t\le N}r_p(x_t).
\end{aligned}
\end{equation*}

Robustness of an until is
\begin{equation*}
\begin{aligned}
\rho(M \; \textsf{until} \; e,\tau)
&=
\begin{cases}
\rho(M,\tau), & \text{if } \min(\operatorname{events}_e(\tau)) = \operatorname{last}(\tau),\\
-\infty, & \text{otherwise}.
\end{cases}
\end{aligned}
\end{equation*}

We observe that duration and event-based termination constraints are interpreted as hard constraints: their violation yields negative infinite robustness, whereas spatial and kinematic constraints admit quantitative violation margins.

\emph{Sequential composition.}
The robustness of sequential composition is the maximum robustness over all possible trace partitions:
\begin{equation*}
\label{eq:quant_serial}
\begin{aligned}
&\rho(M_1;M_2,\tau)
=
\max_{1\le j\le N}
\min\bigl(
\rho(M_1,\tau[0:j-1]),
\rho(M_2,\tau[j:N])
\bigr).
\end{aligned}
\end{equation*}

\emph{Parallel composition and choice.}
%For a mission $M$, define its quantitative prefix semantics by
%\begin{equation*}
%\label{eq:quant_prefix}
%\rho^{\mathrm{pre}}(M,\tau)
%=
%\sup_{\tau':\,\tau\preceq\tau'}
%\rho(M,\tau').
%\end{equation*}
% where $\tau\preceq\tau'$ denotes that $\tau$
% is a prefix of $\tau'$.
% We wrote this earlier

For parallel composition $M_1~||~M_2$ and choice $M_1 \cup M_2$, their robustness is
\begin{equation*}
\label{eq:quant_parallel}
\begin{aligned}
&\rho(M_1~||~M_2,\tau)
=
\min(\rho(M_1,\tau), \rho(M_2,\tau)) \\
&\rho(M_1\cup M_2,\tau)
=
\max(\rho(M_1,\tau), \rho(M_2,\tau)).
\end{aligned}
\end{equation*}

For the duration constraint, we define the robustness as follows:
\begin{equation*}
\begin{aligned}
\rho(M[\Delta],\tau)
&=
\begin{cases}
\rho(M,\tau), & \text{if } \operatorname{dur}(\tau)\in\Delta,\\
-\infty, & \text{otherwise}.
\end{cases}
\end{aligned}
\end{equation*}

\emph{Scenario robustness.}
Let $r_I(x_0)$ denote the robustness of the
initial-state constraints and $r_C(x_t)$
the robustness of the scenario-wide conditions.
The robustness of a scenario $S$ is
% $S=(A,I,M,C)$ is
\begin{equation*}
\label{eq:quant_scenario}
\begin{aligned}
\rho(S,\tau)
=
\min\biggl(
&r_I(x_0),
\rho(M,\tau),
\min_{0\le t\le N}r_C(x_t)
\biggr).
\end{aligned}
\end{equation*}

%We observe that the qunatitive semantics is sound with respect to the qualitative semantics:
%\begin{equation*}
%\label{eq:robust_consistency}
%\rho(S,\tau) > 0
%\implies \tau\in\mathcal{L}(S) \;\; \rho(S,\tau) < 0
%\implies \tau\not\in\mathcal{L}(S)
.
%\end{equation*}

%The robustness degree quantifies the margin of satisfaction or violation for a scenario, and its magnitude depends solely on the chosen atomic robustness functions.
% and not on a metric distance to the set of satisfying traces.
% and need not coincide with a metric distance to the set of satisfying traces.

\section{The \approach Pipeline}
\label{sec:methodology}

\approach automatically generates simulations from \dsl scenario descriptions following the pipeline depicted in 
Figure~\ref{fig:command-architecture}.

%
% ALESSIO: This reads repetitive. We might have said this already in the introduction.
%
% \approach{} addresses the three major challenges to scenario concretization and execution: (1) grounding symbolic objectives in a concrete environment, (2) coordinating actions and generating motion for heterogeneous agents, and (3) evaluating the realized behavior against the original mission constraints. In particular, objectives such as maintaining a position above a moving car cannot be compiled into a single fixed trajectory, because their spatial reference changes throughout execution. 

%A declarative scenario defines the objectives and constraints of a multi-agent mission without prescribing the motion required to realize them. Executing it raises three challenges: grounding symbolic objectives in a concrete environment, coordinating actions and generating motion for heterogeneous agents, and evaluating the realized behavior against the original mission constraints. In particular, objectives such as maintaining a position above a moving car cannot be compiled into a single fixed trajectory, because their spatial reference changes throughout execution.

\definecolor{fig3blue}{HTML}{DAE8FC}
\begin{figure}[t]
\centering
\begin{tikzpicture}
\node[anchor=south west,inner sep=0] (img) {\includegraphics[width=0.92\linewidth,trim=342 29 1 0,clip]{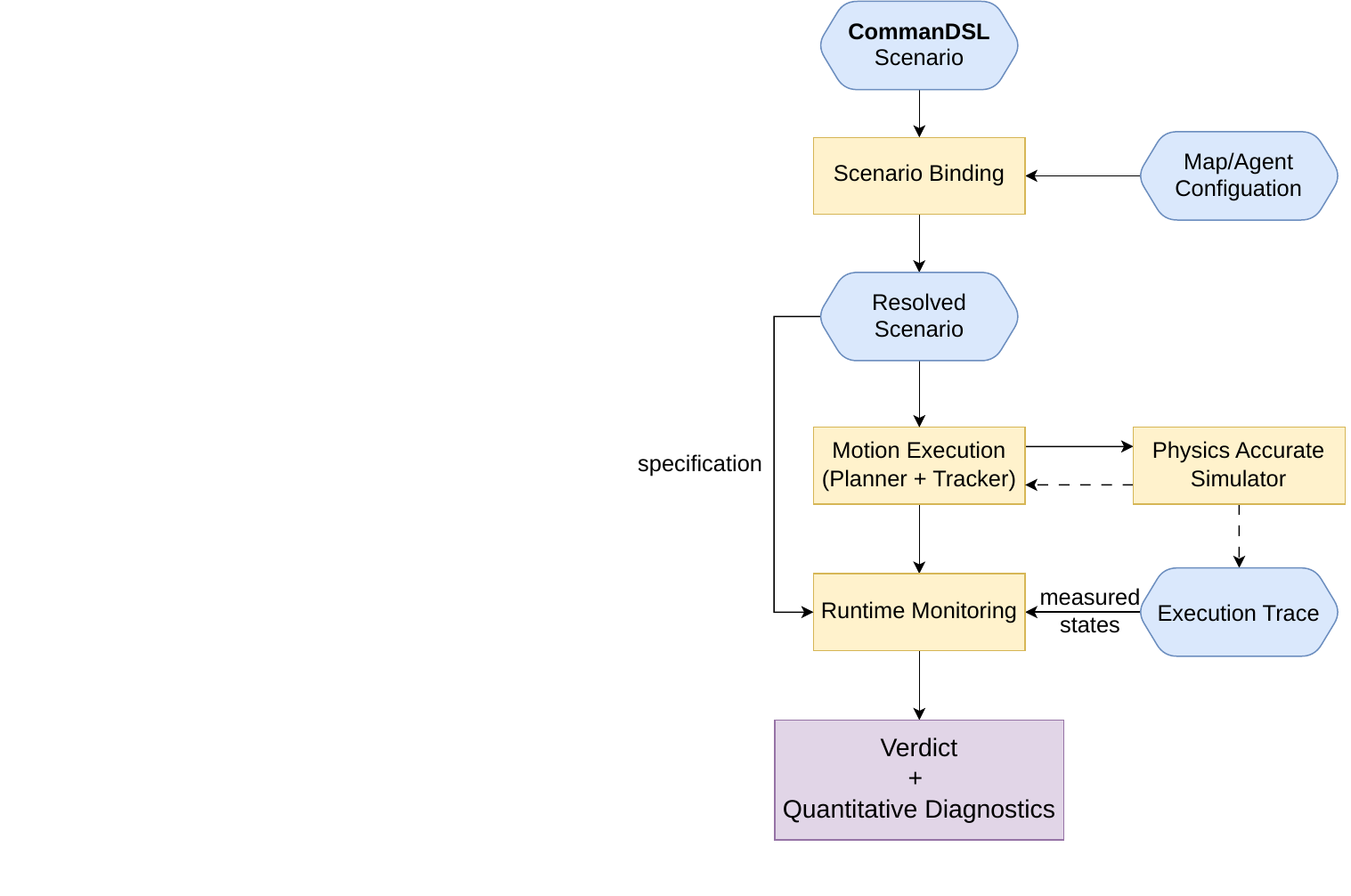}};
\begin{scope}[x={(img.south east)},y={(img.north west)}]
% covers the misspelled label of the drawing with its own fill colour and sets the word again
\fill[fig3blue] (0.748,0.756) rectangle (0.943,0.7905);
\node[inner sep=0] at (0.8457,0.7735) {
% \fontspec{Liberation Sans}\fontsize{7.3}{8}\selectfont
Configuration};
\end{scope}
\end{tikzpicture}
\caption{Overview of \approach{} architecture.}
\label{fig:command-architecture}
\vspace{-10pt}
\end{figure}

%The architecture of \approach{}, illustrated in Figure~\ref{fig:command-architecture}, define
%We address these challenges with \approach{}, a specification-driven multi-agent planning and execution pipeline (Figure~\ref{fig:command-architecture}). 

% \paragraph{Pipeline overview.}
Given a \dsl scenario and an environment configuration, \approach first resolves the symbolic elements of the mission, that is, the names that stand for places and routes (e.g., \texttt{route} and \texttt{landing}) and for the agents taking part in it, into concrete coordinates, path geometries, and simulator assets of the selected map, which yields a concrete scenario.
% \alessio{DONE what does it mean to resolve the symbolic mission elements?}
%
An executor then steps through the scenario's action composition, that is, the serial and parallel nesting of actions in the specification. It starts the actions of each block, detects when an action ends, by arrival, by elapsed duration, or because the branch named in the \texttt{until} clause has finished. It then moves to the next action, generating and tracking motion for the participating agents %along the way
and producing a simulation trace.
% \alessio{DONE what is the scenario's action composition and why should it be interpreted?}

%
Finally, a monitor evaluates the simulation trace against the specification: the initial behaviors, the spatial predicates with their scopes, and the scenario-wide conditions of the resolved scenario,  producing Boolean and quantitative verdicts.
% These constraints are those of the \dsl scenario.
% ; binding only replaces their symbolic names, such as \texttt{route} and \texttt{landing}, with coordinates and geometry, and supplies the tolerances that the scenario leaves to the binding.
% The monitor produces Boolean and quantitative verdicts.
% \alessio{DONE What are the resolved scenario constraints and where do they come from? In the figure, the label says specification...}

%
% ALESSIO: I am not entirely sure this matters here because this choice is not something about the pipeline, rather about the entire approach...
%
% We use the separation between scenario specification and its execution as our main design principle. The same scenario description determines both execution and monitoring, remaining independent of the underlying motion planning and control algorithms. This separation also enables evaluating and comparing different execution algorithms on the same scenario.
Thanks to this design, \dsl scenario descriptions remain independent of the environment and the planning and tracking components, allowing the same scenario to be instantiated under different conditions and enabling direct comparison of different planners and trackers, as we do in Section~\ref{sec:evaluation}.
% \alessio{DONE Execution algorithms are not really defined. I interpret them as those implementing the scenarios, e.g., RoadLogic-like. But I am not sure this makes sense here, since we are talking about the pipeline design. If we mean planning and tracking, then we should say so...}

%Given a \dsl{} specification and an environment binding, the pipeline instantiates mission elements, interprets serial and parallel actions as executable objectives, generates and tracks motion, and monitors the resulting simulation trace. The specification is shared by execution and monitoring but is not rewritten to accommodate the choices of the motion components. This makes it possible to compare different realizations of the same mission and to identify when an otherwise completed action violates its declared constraints.

% Declared here so the map overview floats to the top of page 6.
\begin{figure*}[!t]
\centering
\captionsetup[subfigure]{justification=centering}
\begin{subfigure}[t]{.18\linewidth}
\centering
\includegraphics[width=\linewidth]{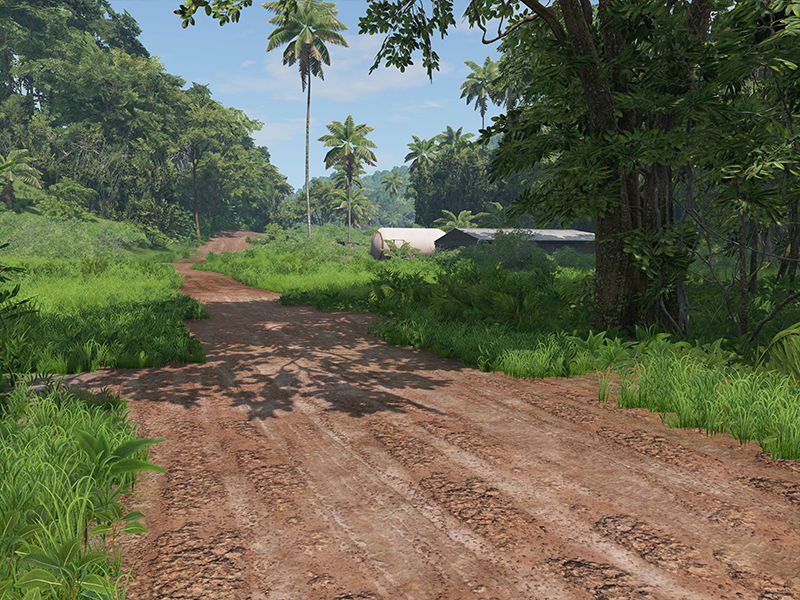}
\caption{A: forest}
\end{subfigure}
\hfill
\begin{subfigure}[t]{.18\linewidth}
\centering
\includegraphics[width=\linewidth]{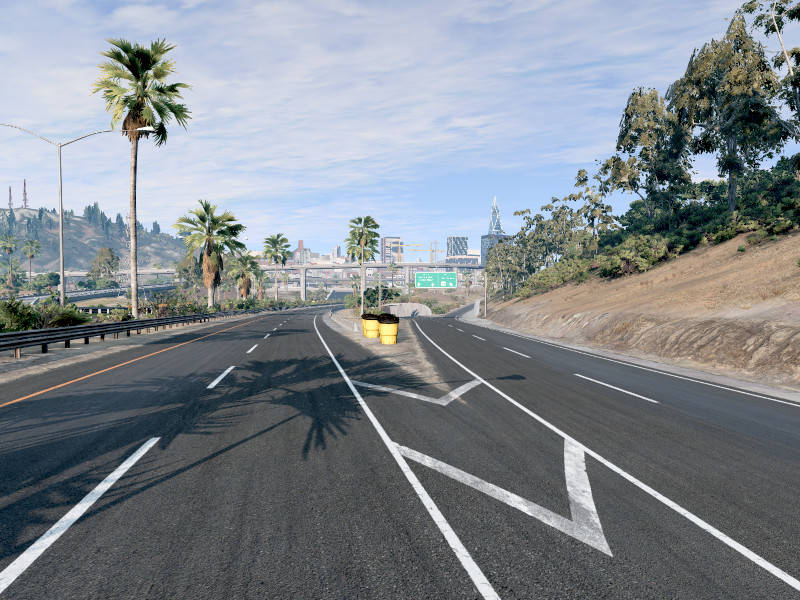}
\caption{B: highway}
\end{subfigure}
\hfill
\begin{subfigure}[t]{.18\linewidth}
\centering
\includegraphics[width=\linewidth]{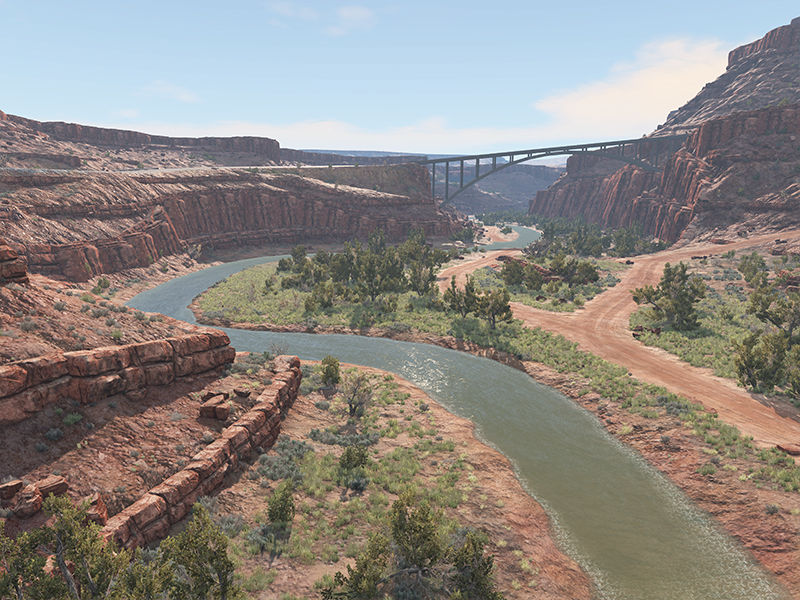}
\caption{C: open desert}
\end{subfigure}
\hfill
\begin{subfigure}[t]{.18\linewidth}
\centering
\includegraphics[width=\linewidth]{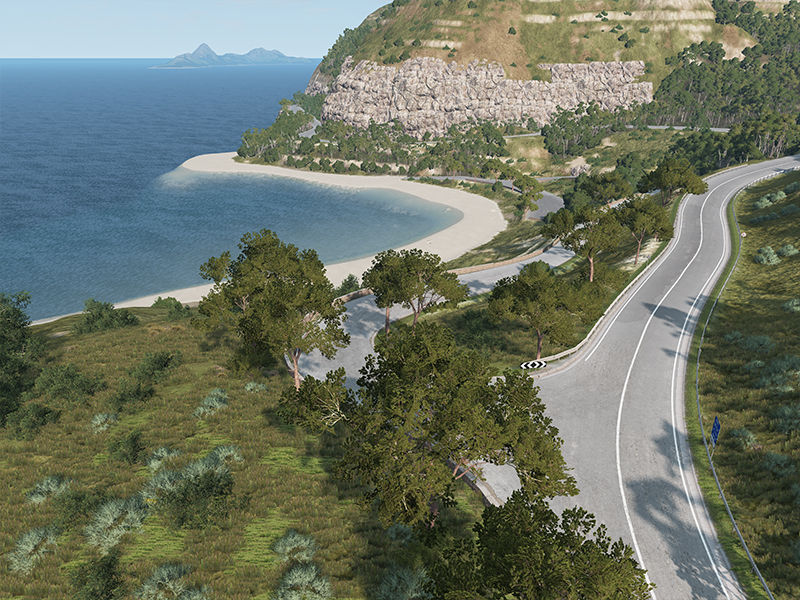}
\caption{D: hilly town}
\end{subfigure}
\hfill
\begin{subfigure}[t]{.18\linewidth}
\centering
\includegraphics[width=\linewidth]{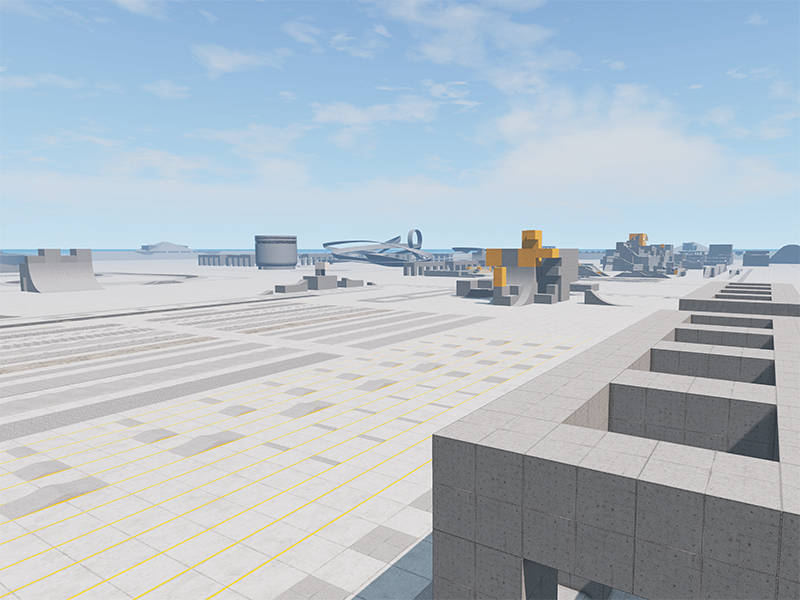}
\caption{E: flat grid}
\end{subfigure}
\caption{Maps used in evaluation (\copyright~BeamNG GmbH~\cite{beamng_tech}).}
\Description{Five preview images of the simulator maps used in the evaluation.}
\label{fig:maps}
\end{figure*}

% \paragraph{Scenario instantiation and binding.} 
\subsection{Scenario Binding} 
Scenario binding resolves symbolic mission elements against a selected simulation environment, thereby allowing \approach to instantiate the same scenario across different maps.
% ,through simple path bindings (Section~\ref{sec:rq2}).
%
In particular, scenario binding maps symbolic locations and routes (e.g.,
\texttt{route} and \texttt{landing}) to concrete coordinates and geometric representations, associates agents with available assets (vehicles), and configures agents' motion. % interfaces. 
The resulting resolved scenario, thus, refines the original scenario by preserving its structure and constraints while including all environment- and simulation-specific information required for its execution in the given map.
%
% Consequently, the same abstract scenario can be instantiated across different maps,through simple path bindings (Section~\ref{sec:rq2}).

% \alessio{DONE The following is hard to follow. Are we saying that something can be statically defined once we have the resolved scenario, whereas the rest must be handled at runtime?}
%
Once the scenario is resolved, some objectives are fixed before execution starts, while others can only be determined at runtime. Objectives that refer to the map alone, such as a prescribed path, are fixed: the binding constructs the path geometry, and the jerk-limited trajectory generator Ruckig~\cite{berscheid2021ruckig} assigns its timing subject to the configured speed, acceleration, jerk, and minimum-duration constraints. Objectives that refer to another agent, such as \texttt{fly() with above(...))} in Listing~\ref{lst:follow}, cannot be fixed in advance because the reference agent moves. The executor therefore recomputes their target region at each simulation step from the observed position of the reference agent, so that the same language-level spatial relation guides execution while its reference moves.

%A \emph{binding} resolves symbolic places such as \texttt{route} and \texttt{landing} to coordinates in a selected map, associates each agent with a simulated vehicle model, and configures the corresponding motion interfaces. The mission remains unchanged across maps for which a suitable binding is provided (Section~\ref{sec:rq2}). The resolved scenario supplies both the executable action objectives and the constraints evaluated by the monitor. For prescribed paths, the binding constructs the path geometry and the jerk-limited trajectory generator Ruckig~\cite{berscheid2021ruckig} assigns timing subject to the declared speed, acceleration, jerk, and minimum-duration limits. In contrast, a relational action produces a moving target: for the \texttt{maintain(above(...))} action in Listing~\ref{lst:follow}, the target region is updated at every tick using the observed position of the driving car. Thus, the same language-level relation can guide execution even when its reference agent moves.

\subsection{Action Coordination and Motion Generation} 
Motion Execution interprets the temporal composition of the resolved scenario and coordinates action activation and termination.
In a serial composition, actions activate sequentially as their operational completion conditions are met. In a parallel composition, branches activate concurrently and terminate according to their declared \texttt{until} conditions.
Nested compositions are handled recursively, enabling agents to pursue coupled, time-varying objectives.

Each active action is translated into a motion objective for the corresponding agent, such as following a route, reaching a location, staying inside a region defined relative to another agent (e.g., the cone above the car's roof for \texttt{fly() with above(...))} in Listing~\ref{lst:follow}), 
% \alessio{DONE What does it mean: maintaining a relative spatial region? To keep the agent within a specific region?}
or approaching a moving landing platform.

% ALESSIO: We never descrive how motion is achieve and what is a motion stack...
% The agent's motion stack separates three responsibilities: 
Three components realize each agent's motion:
% stack separates three responsibilities: 
(1) the \emph{planner}, which generates a path or local reference from the active objective, observed state, and sensed obstacles;
(2) the \emph{tracker}, which converts this reference path into motion commands; and (3) the \emph{adapter}, which interacts with the simulator to apply the motion commands and retrieves the agent state.
% to the simulator and retrieves the resulting agent state.
% \alessio{Does this belong to the empirical evaluation or is this a design/implementation choice?}
% To evaluate 
\approach can be configured to use different planner and tracker implementations. In this work, we investigate the use of representative planners, global A* planning over a voxel representation of sensed free space and reactive 3DVFH+~\cite{vanneste2014vfh}, and trackers, pure pursuit and PID control, yielding four possible configurations.

\subsection{Specification-based Monitoring and Replay}
\label{sec:replay}
Motion objectives may evolve during simulation execution.
For instance, to avoid an obstacle, an agent may deviate from the originally computed path, which may, in turn, cause it to violate some scenario constraints.
% to reach its destination while 
%
Since these situations arise only at runtime, for instance because map elements such as light poles and cables fall outside the scope of declarative scenario specifications, \approach verifies the validity of the simulations after they complete.

In the monitoring stage, \approach evaluates the observed execution against the constraints of the resolved scenario.
It does so by translating the \dsl scenarios into symbolic automata where \emph{states} represent atomic actions corresponding to individual behavior segments, and \emph{transitions} guarded by temporal and spatial predicates ensure correct ordering and composition.
% constraints prescribed by the scenario.
% capture their composition. Specifically 
%
% Transitions are guarded by temporal and spatial predicates that constrain the progression between actions and ensure that the automata capture the ordering and constraints prescribed by the scenario.
%
This automata construction is inspired by  RoadLogic~\cite{bartocci2026roadlogic}. However, unlike RoadLogic, whose predicates are defined on vehicles traveling on lanes in a road network, \approach supports three-dimensional relations and heterogeneous agents. It also extends beyond RoadLogic by monitoring cooperative multi-domain missions.
% and quantitative diagnostics of simulated executions. 

We use algebraic runtime verification~\cite{jaksic2018algebraic} to monitor symbolic automata specifications under the Boolean semiring, yielding a \emph{qualitative} monitor that answers whether the observed execution meets all scenario constraints, and under the Min-Max semiring, yielding a \emph{quantitative} monitor that measures how well the operational objective is met.
%
% Additional statistics such as the \emph{hold ratio} enable reasoning about how often an execution satisfies all defined constraints. 

\approach also labels each violation with a likely cause.
% \alessio{DONE The following paragraph is hard to follow and must be rewritten}
%
During execution, the executor logs the intervals in which an agent left its reference because an obstacle blocked its path or the required position. A violation that overlaps such an interval is labeled an \emph{obstacle} deviation; any other violation is labeled a \emph{tracking} deviation. The label is a diagnostic aid rather than a causal claim: it tells the tester where to look first, and in Section~\ref{sec:rq1} it separates violations incurred while avoiding map elements that the specification does not model from violations caused by the tracker itself.
\section{Empirical Evaluation}
\label{sec:evaluation}

\subsection{Research Questions}

\noindent\textbf{RQ1 (Feasibility)}.
\textit{Can \approach instantiate multi-domain declarative scenarios as simulations that match the specified constraints?}

\approach's approach to instantiating declarative scenarios relies on configuring planning and tracking statically.
Elements that appear only at runtime may cause agents to react autonomously, possibly invalidating the simulations, even if they complete their missions.
This raises the question of whether, and how often, \approach generates valid simulations.

To answer this question, we defined seven \dsl scenarios in which autonomous agents perform tasks of varying complexity. 
% \alessio{add a sentence describing the scenarios}
Namely, the scenarios are:
\emph{Navigation}, in which a drone flies to a goal freely;
\emph{Arch and land}, in which a drone follows a prescribed (sinusoidal) path;
\emph{Car following}, in which a drone stays two meters above the roof of a leading car;
% with its heading aligned
\emph{Pair following}, in which two drones follow a leading car, one above its roof and one behind it on the right, keeping always a minimum separation from each other and from the car;
\emph{Formation changes}, in which three drones fly in a triangular formation behind a leading car, while periodically changing the leading drone in the formation;
and \emph{Landing on car}, resp. \emph{on ship}, in which a drone hovers above a moving vehicle, resp. sailing ship, lands on it, and remains in contact with it.
Videos of all seven scenarios, and of \emph{Navigation} on each of the five maps, are available as anonymous supplementary material.\footnote{\url{https://doi.org/10.5281/zenodo.24013958}}

We used \approach to instantiate each scenario twenty times, ten times with A* and Pure Pursuit and ten times with A* and PID. Each run perturbs the agents' starting positions and, for \emph{Navigation}, the goal.
\emph{Navigation}, \emph{Arch and land}, \emph{Car following}, and \emph{Landing on ship} run on Map~A, whereas \emph{Pair following}, \emph{Formation changes}, and \emph{Landing on car} run on Map~B (see Figure~\ref{fig:maps}).
Using our quantitative monitors, we counted how many times the resulting simulations fulfilled all constraints, how many times the agents completed the mission but fulfilled only some constraints, and how many times the agents failed the mission.

\begin{figure}[!t]
\centering
\includegraphics[height=4.5cm]{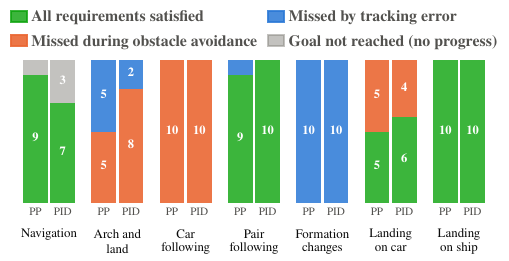}
\caption{RQ1: Feasibility. Scenario validity using Pure Pursuit (PP) and PID across the seven scenarios.}
% Monitors' verdict for the seven scenarios, per tracker: Pure Pursuit (PP) and PID, ten runs each.}
\label{fig:outcomes}
\end{figure}

\smallskip

\noindent\textbf{RQ2 (Generality)}. %Reusability)}.
\textit{Does \approach produce valid scenarios under different configurations of maps, planning, and tracking?}

Declarative scenario languages decouple scenario definition from instantiation and execution, enabling the same scenario to be instantiated multiple times in various forms. \approach can be configured to instantiate scenarios in various maps using different planners and trackers, raising the question of whether it can generate valid simulations in multiple configurations.

To answer this question, we selected one scenario (\emph{Navigation}) and used \approach to instantiate it across five maps representing varied landscapes, from forests and deserts to suburban roads and highways (see Figure~\ref{fig:maps}). We ran all four planner-tracker combinations, sampled $20$ initial locations per combination per map, and counted how often the resulting simulations satisfied all constraints.

\smallskip

\noindent\textbf{RQ3 (Effectiveness)}. %Reusability)}.
\textit{Can \approach expose failures in the SUT?}
Scenario-based testing aims to validate autonomous systems under nominal and critical conditions to expose failures. This question investigates how well \approach does so in multi-domain scenarios.

To answer this question, we tested two drone configurations (combined A* + Pure Pursuit and combined A* + PID) in the \emph{Car following} scenario.
Specifically, we tested both SUTs in $60$ scenario variants generated by implementing four driving patterns and counted how many times each SUT failed to meet the specifications.

% The aim is to investigate to
% \subsection{Experimental Setup}
% We evaluate them in BeamNG.tech~\cite{beamng_tech}, using a ray-sensing drone as SUT. Our implementations combine global A* or reactive 3DVFH+~\cite{vanneste2014vfh} planning with pure-pursuit or PID tracking, while cars and ships execute prescribed behaviors deterministically. Each scenario--binding--configuration combination uses ten seeds, or twenty for the navigation ablation. We report four measures. The \emph{strict verdict} indicates satisfaction, \emph{robustness} measures signed satisfaction margins in tolerance units, the \emph{first violated condition} names the constraint that decides a violation, and the \emph{hold ratio} measures the fraction of an action's duration during which its maintained relation holds (Section~\ref{sec:semantics}).

\subsection{RQ1: Feasibility}
\label{sec:rq1}

Figure~\ref{fig:outcomes} summarizes results from running the seven scenarios ten times with each tracker, Pure Pursuit (PP) and PID, as stacked bar plots.
For each scenario, the two bars (PP on the left, PID on the right) show how many simulations satisfy all conditions (green), how many simulations completed while satisfying only some conditions (orange identifies violations caused by obstacle avoidance; blue identifies violations caused by tracking errors), and how many simulations did not complete.

\begin{figure}[t]
\centering
\includegraphics[width=\columnwidth]{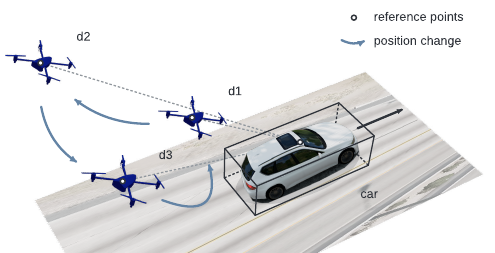}
\caption{Illustration of the \emph{Formation changes} scenario. Three drones maintain assigned positions in the formation while following a leading car.
The formation reconfigures periodically ($14$\,s), and drones have $12$\,s to swap positions.}
\label{fig:formation}
\end{figure}

From these results, we observe that although the agents completed their missions in all scenarios and in $97$\% of simulations, only about half (47\%) of simulations satisfied all conditions and are thus considered valid implementations of the original scenarios.
This result confirms that \approach can generate executable and valid simulations; however, it also shows that mission completion does not imply specification satisfaction and that across scenarios, completion and satisfaction rates differ, with some scenarios always (or never) satisfying all conditions, while others showing mixed results.
Among those that never satisfy all conditions, \emph{Car following} consistently failed because environmental elements caused the agents to detour, violating the specifications, while for \emph{Formation changes} the problem is rooted in the scenario itself. In this scenario, we observed that the drones always reached the prescribed formation positions; however, because swapping places takes time that the specification does not account for, every run violates it (Figure~\ref{fig:formation}).

% \emph{Arch and land} shows a mixture of 
% completes but leaves its prescribed corridor during obstacle avoidance, while pair following violates the \texttt{above} relation on a few occasions.
% before maintaining it for the remaining drive. 
% Robustness quantifies the violations, while the hold ratio distinguishes sustained tracking from time spent outside the required relation.
% Declare wide plots early: in two-column mode they normally appear on the next page.

To summarize, 
% these results distinguish the feasibility of executing a declarative scenario from the satisfaction of its constraints. 
% All seven scenarios can be instantiated, executed, and monitored, demonstrating the applicability of the framework to heterogeneous missions involving navigation, cooperative motion, and contact. However, strict satisfaction varies considerably across scenarios. While pair following and ship landing achieve high satisfaction rates, other missions exhibit systematic violations.
% These outcomes are informative: they
the results expose discrepancies between operational objectives and the constraints imposed by the original scenario descriptions, including premature action transitions, tracking inaccuracies, and coordination errors. Thus, the evaluation demonstrates not only the execution of multi-domain scenarios but also the ability to assess the correctness of their realized behaviors independently of the executor's completion criteria. 
% These diagnostics also provide the basis for the constraint analysis in Section~\ref{sec:ablation}.

\subsection{RQ2: Generality}
\label{sec:rq2}

\begin{figure}[t]
\centering
\includegraphics[width=\linewidth]{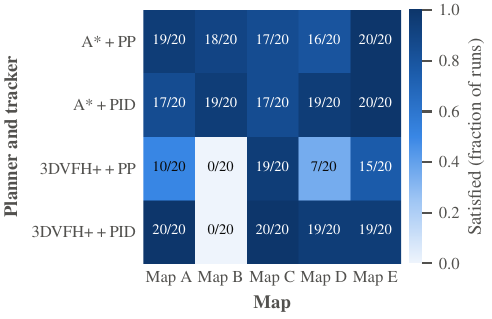}
\caption{RQ2: Generality. \approach can generate scenarios in almost all configurations of maps, planner, and tracker.}
% We run the same navigation scenario on five maps, sampling 20 starting positions across each map. The figure shows how often the drone reaches its goal while meeting every requirement, with each planner and tracker combination.}

\label{fig:rq2-heatmap}
\vspace{-12pt}
\end{figure}
Figure~\ref{fig:rq2-heatmap} shows the results from instantiating the \emph{Navigation} scenario $20$ times for each of the four combinations of planner and tracker across the five maps as heatmap. The shade of the cell highlights \approach's success ratio (darker is better).

From these results, we observe that \approach produced valid scenarios in all the maps, although not all tracker and planner configurations were equally successful. For instance, the reactive planner (3DVFH) always failed on Map~B at the highway's overhead gantries; by contrast, the global A* planner cleared them almost all the time.
We also observe that instantiating the same scenario across maps preserved meaningful differences in the simulation outcomes.
%\alessio{DONE We do not measure costs... why reporting this comment here?}
%
Thus, a shared specification supports comparison across environments that challenge motion configurations differently, potentially exposing failures that would otherwise go undetected.
The experiments demonstrate execution of heterogeneous multi-domain missions and portability of scenario specifications across different simulation environments and planner–tracker configurations.

% \alessio{This is unclear... Didn't we say we use only Navigation in this experiment? We are we talking about multi agents and car following?}
% The multi-agent scenarios provide complementary evidence (Figure~\ref{fig:outcomes}). In particular, the same car-following specification maintains the required relation on the highway but fails under a tree-rich environment, with the car speed, tolerance, and tracker held fixed. For the tested configurations, this comparison helps expose any environmental limitations without requiring the mission constraints to be rewritten.

% \textbf{Environmental conditions.}
% We also reuse the navigation specification under altered weather, lighting, wind, and sensing conditions. Fog, night, and rain leave the verdicts unchanged, as expected for ray-based sensing that depends on geometry rather than rendering. Steady wind is tolerated, while gusts cause failures in every configuration in some runs. Reduced scan rates and delayed scans do not change the navigation outcomes in the tested settings. These results demonstrate portability of the specification while bounding the conclusions drawn from each variation: reuse enables controlled comparisons, but a condition affects the verdict only when it influences the simulated SUT.

\subsection{RQ3: Effectiveness}
\label{sec:rq3}

% Put sampling below the RQ3 text and queue the wide sensitivity plot for the next page.
\begin{figure}[t]
\centering
\includegraphics[width=\columnwidth]{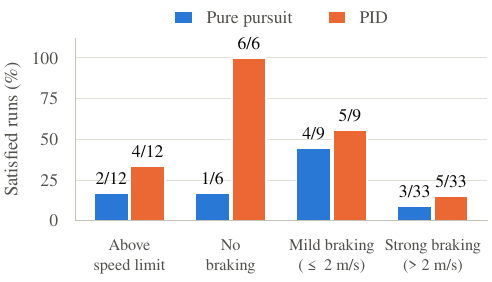}
\caption{RQ3: Effectiveness. Test passed by the SUTs while following a vehicle under various driving behaviors.}
% car behavior on map B. We test each drone tracker on the same 60 sampled car behaviors, using the A* planner. Labels report runs that meet the constraints satisfaction, grouped by the car's speed and braking intensity.}
\label{fig:rq3-sampling}
\vspace{-12pt}
\end{figure}

We assess whether \approach can expose failures in the SUTs by instantiating the same \dsl \emph{Car following} scenario while varying the car's behavior.
We tested two drone configurations on $60$ test cases implementing four driving patterns.
Figure~\ref{fig:rq3-sampling} reports the number of passed tests by the SUT as bar plots. 

% Setup - ALESSIO: I am not sure whether this helps or distracts the reader
% Using A* and both trackers (PP, PID), we first varied car speed, periodic braking, and observation delay to investigate each tracker's limitations.
% The results from this calibration study revealed different limitations of the two tracking algorithms: PID satisfied the specification up to the drone's speed limit ($13$\,m/s), whereas Pure Pursuit (blue) temporarily violated the constraint (it maintained the required distance for over 90\,\% of the drive). However, above this limit, neither tracker can maintain the required relative position. 
% We also observed that stronger braking caused overshooting, while observation delays led to violations from $100$\,ms onward.
% %
% Separation and collision constraints remain satisfied throughout these sweeps. 
% We then sample 60 car behaviors from a single parameterized specification, combining different speeds, braking intensities, durations, frequencies.

The results revealed several limitations of the two tracking algorithms: 
PID (orange) satisfied one third of the cases, whereas Pure Pursuit (blue) satisfied only one sixth. In all these cases, the SUTs violated the \texttt{above} relation.
We observed that higher speeds and stronger braking are associated with lower robustness, while lane offsets up to $3$\,m showed no detectable effect.
We conclude that \approach exposed failures in the SUT and that quantitative monitoring helped us characterize each tracking algorithm's limitations.

\subsection{Discussion}
\label{sec:ablation}

\begin{figure}[!t]
\centering
\includegraphics[width=\columnwidth]{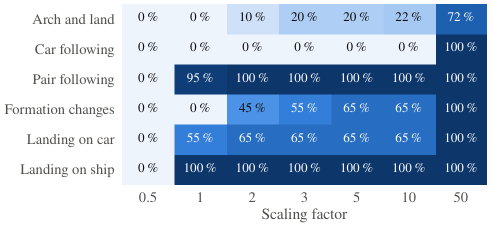}
\caption{Discussion. Share of simulations satisfying all conditions after jointly scaling all tolerances and re-monitoring the simulations recorded in RQ1. A factor of 1 preserves the original tolerances, and 2 doubles them. Appendix~\ref{app:sweep} shows the effect of scaling each tolerance individually.}
\label{fig:spec-sweep}
\end{figure}

\begin{figure}[!t]
\centering
\includegraphics[width=\columnwidth]{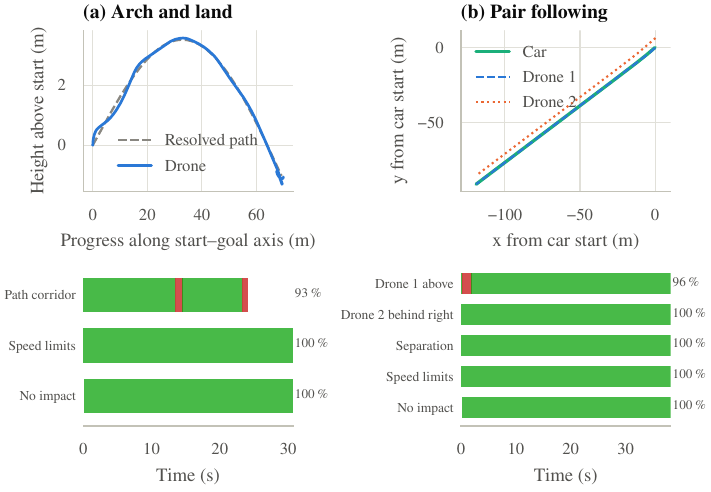}
\caption{Discussion. Two completed but violated runs, \emph{Arch and land} on Map~A and \emph{Pair following} on Map~B. Top: executed motion. Bottom: the \approach{} monitor, green while a condition holds and red while it is violated, with the hold ratio of each condition.}
\label{fig:traces}
\vspace{-15pt}
\end{figure}

Most simulations in RQ1 completed their missions but violated some conditions, thus invalidating them. 
% the simulated environment, 
This result suggests possible limitations of our approach (e.g., trackers, planners) and the SUT (e.g., bugs), incompatibility between the scenario and the simulation environment (e.g., too many obstacles, missing features), and other issues with the scenario specifications.
For instance, tight tolerances in the scenario specifications might make the task infeasible (in a given simulation environment), limiting their value for validating multi-domain autonomous systems. 

To identify these cases and help testers adjust expectations and test oracles, \approach can replay recorded simulations under different tolerance regimes without re-executing the simulations.
% by analyzing the traces, .
%
We used \approach to investigate how RQ1 results change under scaled tolerances.
Specifically, we tighten the tolerances (scaling factor $0.5$) and relaxed them (scaling factors $2$, $5$, $10$, and $50$).\footnote{A scaling factor of $1$ corresponds to the original setup.}

Figure~\ref{fig:spec-sweep} shows the share of simulations that satisfied all conditions for each tolerance configuration and for all seven scenarios except \emph{Navigation}, since violations (collisions and failed missions) are unrelated to tolerances.
Figure~\ref{fig:spec-sweep-panels} in Appendix~\ref{app:sweep} illustrates the median robustness achieved across tolerances and scenarios.
% extends reports the results as
% We report more results about this (in Appendix~\ref{app:sweep}) 
% , where $1$ preserves the original scenario. \emph{Navigation} is omitted because its violations are impacts or incomplete missions, which tolerances do not affect.
%
These results show that tightening tolerances (scaling factor $0.5$) invalidates all simulations, whereas loosening them too much (scaling factor $50$) drastically increases the number of valid cases, confirming our expectations. 
However, we also observe different effects on simulation validity when relaxing constraints across scenarios.
Increasing the tolerance between scaling factors $2$ and $10$ had almost no effect on \emph{Pair following}, \emph{Landing on car}, and \emph{Landing on ship}, which gained only one, resp. two, valid simulations, so their violations are marginal tracking errors.
Likewise, \emph{Car following} remains violated, confirming that its failures stem from the detours observed in RQ1 and could only be resolved by being very lenient (scaling factor $50$).
\emph{Arch and land} and \emph{Formation changes} instead expose issues in the scenarios. In the former, the drone initiates landing before reaching the end of the arch; in the latter, no single wider tolerance satisfies a run, because the drones miss their positions in angle and in distance at once, and widening all tolerances together satisfies 9 of 20 runs at a factor of 2 and 13 of 20 at a factor of 5. 
% Tightening is equally informative: at factor $0.5$, \emph{Landing on ship} fails on contact, its limiting condition.

Figure~\ref{fig:traces} shows two simulations in which the agents completed their mission but failed to fulfill the constraints.
In \emph{Arch and land} (left side), the drone leaves the tolerated space around its path (dashed line) two times.
% accounting for $7$\% of the action.
% \alessio{. Not sure what this 7\% means. It seems that this is the missing part in the bars...
% The corridor is not visible on the plot; also the drone completed the track, so there should be green after the second red bar?}
%
In \emph{Pair following}, Drone 1 is not above the car during the first two seconds of the follow action.
% that is, $4$\% of its duration. 
Since the conditions associated with that drone are scoped as \texttt{all\_times}, they must hold at every instant; thus, although brief, the observed deviations flagged the entire simulation as invalid. 
Notably, in all the \emph{Car following} runs of RQ1, the drone lost the car for long stretches. In these cases, the simulations are also flagged as invalid, even though their criticality differs.

To help testers distinguish these cases, \approach reports the \emph{hold ratio} for each constraint, i.e., the share of an action duration in which the constraint holds.
This result suggests that \dsl should let designers state how long each condition may be violated, for example, by requiring it to hold for at least a given share of an action.
This aspect opens the door to normative reasoning and would nicely complement the spatial tolerances already included in our declarative language. We plan to include it in future work.

% Thus, replay distinguishes execution limitations from overly tight scenarios without additional simulations, although it does not justify the relaxed tolerances, since the same simulations guide and evaluate the adjustment.

\section{Threats to Validity}
\label{sec:threats}

% We discuss the threats to the validity of our evaluation following the classification of Wohlin et al.~\cite{wohlin2012experimentation}, together with the measures we take to mitigate them.

\textbf{Construct validity.}
We measure scenario satisfaction through the strict verdict and robustness.
A verdict therefore reflects both the realized behavior and the tolerances we chose when writing the specification; a different choice could change the satisfaction rates.
% in Figure~\ref{fig:outcomes}.
To make this dependence explicit, we re-assessed the recorded runs under scaled tolerances (Section~\ref{sec:ablation}) and reported which condition decides each verdict rather than the satisfaction rate alone.

\textbf{Internal validity.}
Stochastic variability in the simulation and reactive planning may influence scenario outcomes. We mitigate this threat by running each scenario instance multiple times ($20$) and under various configurations (maps, trackers, and planners).
% For RQ1, we perform 20 runs per scenario, using ten seeds per tracking algorithm. For RQ2, we evaluate each planner-tracker combination on 20 runs per map, varying routes and seeds. For RQ3, systematic behavioral variations use five seeds per setting and tracker, while the sampling experiment evaluates both trackers on the same 60 sampled car behaviors to enable paired comparisons. 
The tolerance analysis re-evaluates recorded traces without additional simulations. We reported satisfaction counts and median robustness rather than relying on individual runs. Given the limited sample sizes~\cite{arcuri2011practical}, we avoid statistical claims about small differences and focus on consistent, practically meaningful effects.
Moreover, simulated executions can diverge from physical ones~\cite{stocco2023mind}, so our verdicts characterize the SUT only in simulation.

\textbf{External validity.}
Our results come from a single simulator with two drone configurations as SUTs, and may not generalize to other simulators, vehicles, or systems. 
% In particular, the drone uses LiDAR rather than cameras, and the cars and ships follow prescribed behaviors rather than reacting to the environment. 
To mitigate this threat, we evaluate four planner and tracker configurations on seven scenarios across five maps. In RQ3, we varied the NPC's behavior.
Although limited in number, our scenarios cover realistic situations, exemplary multi-domain missions, and differ in scenery, terrain, and road layouts.

\section{Conclusions and Future Work}

We introduced \dsl{}, a declarative language for specifying multi-domain scenarios involving heterogeneous agents, and \approach{}, a configurable framework that instantiates these missions in high-fidelity simulations and monitors their execution. \dsl{} contributes three-dimensional spatial and contact relations together with their qualitative and quantitative semantics, which give mission requirements a meaning that is independent of the planning and control algorithms used to realize them. \approach{} thus provides a foundational framework for scenario-driven analysis of heterogeneous multi-agent systems in rich environments.

% We plan to further develop \approach{} in multiple directions. In this work, we assume access to the ground truth from the simulator. We will extend \approach{} by equipping agents with sensor-based decision making. We intend to use \dsl{} together with \approach{} for training AI-based agents and ensure their safe operation using certificates. We will investigate generative AI methods, such as diffusion models, to additionally facilitate the passage from scenario descriptions to realistic simulations. Finally, we plan to explore the use of \approach{} to enable simpler sim2real.   co%ntributes an execution pipeline in which planners, trackers, and environments are interchangeable, so that the same scenario can be instantiated in many forms and every execution is judged against the original specification.

%Our experiments on seven scenarios and five maps show that \approach{} instantiates valid multi-domain simulations, that the same scenario can be reused across environments and motion configurations, and that varying the behavior of the other agents exposes failures of the SUT that mission completion alone would conceal. They also show that quantitative monitoring turns a violated verdict into a diagnosis, separating marginal violations from execution limitations and overly tight scenarios without additional simulations.

We plan to further develop \approach{} in multiple directions. While the current implementation relies on simulator ground truth, we intend to incorporate sensor-fused state estimates into the planning and tracking components. We also aim to use \dsl{} and \approach{} to support the training of AI-based agents and the development of learned safety certificates. We will also investigate generative AI techniques to translate natural-language mission descriptions into \dsl{} and to generate diverse, realistic simulation environments and behaviors from these specifications, using diffusion models constrained by \dsl{}.  Finally, we plan to explore how \approach{} can support sim-to-real transfer.

%Across seven scenarios and five environments, the evaluation demonstrates executable mission composition, reuse of specifications, and falsification through variations in other agents' behavior. The monitors expose violations that mission completion alone conceals, distinguish brief deviations from sustained failures, and identify decisive constraints through offline re-evaluation.

%The resulting contribution extends beyond the implementation: the relations and monitoring encoding are defined over agent states and action traces rather than simulator-specific interfaces. They can therefore support other simulation backends through suitable bindings and adapters, although this portability remains to be evaluated. Future work will investigate such integration and use quantitative robustness to guide the generation of violating scenarios.

\section*{Use of Generative AI}
We used Anthropic’s Claude Opus 5 for implementation assistance with routine coding and debugging of the planners and trackers, and for troubleshooting the BeamNG.tech setup.

% acmart hides this block under the `anonymous' class option (double-blind submission).
%\begin{acks}
%This research was funded in whole or in part by the Austrian Science Fund (FWF) 10.55776/DOC1345324. The resources and services used in this work were provided by the VSC (Flemish Supercomputer Center), funded by the Research Foundation - Flanders (FWO) and the Flemish Government.
%\end{acks} 

% \alessio{The references' font seems to small, is there a way to check that this is the correct format? Larisa: it is the acmart behaviour}
\bibliographystyle{ACM-Reference-Format}
\bibliography{references}

\appendix
\twocolumn[{\normalfont\normalsize%
\section{Effect of Individual Tolerances}
\label{app:sweep}
\begin{center}
\includegraphics[width=.95\textwidth]{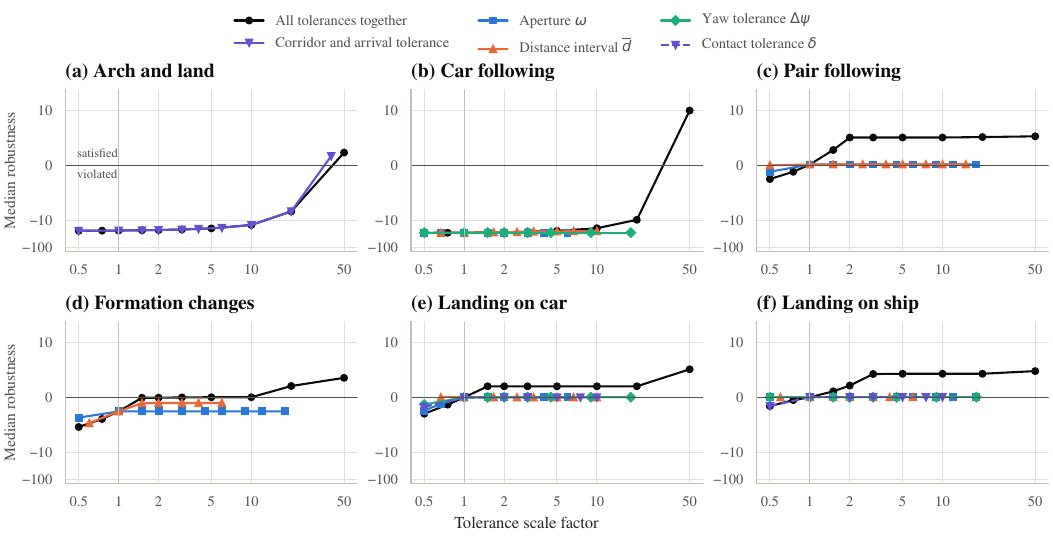}
\captionof{figure}{Median robustness, in tolerance units, when one tolerance (coloured) or all tolerances (black) are scaled by the factor on the horizontal axis, where 1 is the specification as written. Values above $0$ are satisfied, and a coloured line that rises with the black one marks the tolerance that decides the boolean monitor verdict.}
\label{fig:spec-sweep-panels}
\end{center}
}]

Figure~\ref{fig:spec-sweep-panels} complements Figure~\ref{fig:spec-sweep} by scaling each tolerance of a scenario alone. For every scenario with tolerances, it shows the median robustness of the 20 recorded runs when one tolerance or all tolerances together are scaled, and the runs are judged again without new simulation.

\vfill\null\pagebreak

\end{document}